\documentclass[10pt,twocolumn,letterpaper]{article}

\usepackage[pagenumbers]{arxiv}

\definecolor{arxivblue}{rgb}{0.21,0.49,0.74}
\usepackage[pagebackref,breaklinks,colorlinks,allcolors=arxivblue]{hyperref}
\usepackage{booktabs}
\usepackage{array}
\usepackage{tabularx}
\usepackage[table]{xcolor}
\usepackage{multirow}
\usepackage{float}
\usepackage{xfrac}
\usepackage{hhline}
\usepackage{stfloats} 
\usepackage{xcolor}

\title{Predicting Final Model Behavior with Function Coordinates is Feasible}

\author{
George Stoica$^{1,2}$ \quad
Yashas Samaga$^{2}$\\
Ali Farhadi$^{2}$ \quad
Ranjay Krishna$^{2}$ \quad
Judy Hoffman$^{1,3}$\\
$^{1}$Georgia Institute of Technology \quad
$^{2}$University of Washington \quad
$^{3}$UC Irvine\\
{\tt\small gstoica3@\{gatech,cs.washington\}.edu}
}

\begin{document}
\maketitle
\begin{abstract}

Forecasting a model's final performance from partial training trajectories can reduce the cost of large-scale pretraining. 
Existing approaches typically predict aggregate metrics such as accuracy or loss, but these metrics provide an incomplete picture of how a model will behave on individual examples. 
We introduce the problem of \textit{function-space endpoint forecasting}: estimating a model's final predictive 
behavior from its partial training trajectory. We represent models through \textit{function coordinates}, the predicted class distributions over a fixed evaluation set, and use a simple non-parametric estimator from analog forecasting that transfers changes in function space from similar completed runs to forecast the endpoint of an unseen run. We study 1,061 CLIP vision-encoder pretraining runs comprising over 15,500 checkpoints across 13 Vision Transformer configurations and three pretraining datasets. We find that observing as little as 20\% of a new run enables strong estimates of its final predictions, both for runs sharing an architecture with previously completed models and for larger architectures forecast from smaller ones. In the matched-architecture setting, the estimator achieves approximately 0.5--0.7 nats of KL divergence from the final distributions, compared with 1.8--2.1 nats for the latest observed checkpoint.
These estimates also predict aggregate and per-class accuracy competitively with direct learning-curve extrapolation, while supporting finer-grained predictions of individual class decisions and confusion matrices. 
Our results establish that a model's final predictive behavior can be forecast early in training, extending performance forecasting from aggregate metrics to individual examples. 
\url{https://github.com/gstoica27/PredictingModelBehavior}.
\end{abstract}    
\begin{figure*}[t]
    \centering
    \includegraphics[width=1.0\textwidth]{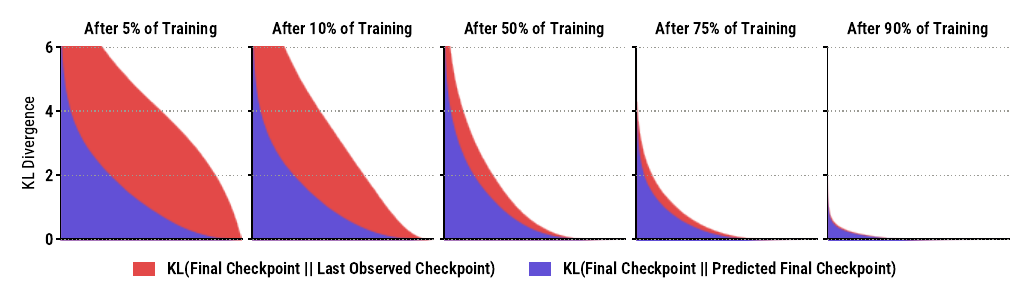}
    \caption{
        \textbf{Estimating a final model's behavior on \textit{every image} in the ImageNet-1K~\cite{deng2009imagenet} validation set from its partial training trajectory \textit{is possible}.}
        For every image (x-axis) we compare the probability distribution of the final checkpoint of a ViT-L/32~\cite{dosovitskiy2021image} trained on 1.28B DataComp 1B~\cite{gadre2023datacomp} samples with two others, by their KL divergence to it (y-axis, clipped at 6).
        Each curve shows its per-image divergences sorted in decreasing order, separately for each curve and panel.
        \textcolor[HTML]{6250d6}{Purple}: the final distribution estimated from the first $x\%$ of the trajectory with a non-parametric model, and \textcolor[HTML]{e34948}{red}: the distribution of the last observed checkpoint of the same trajectory.
        After 10\% of training the estimate is already much closer to the final checkpoint than the last observed checkpoint is, and it improves as more of the trajectory is observed, whereas the last observed checkpoint itself is a poor proxy until late in training.
    }
    \label{fig:teaser}
\end{figure*}
\section{Introduction}
\label{sec:introduction}
Training large vision-language models is computationally expensive. 
It requires more than a single run, with multiple ablations across model architectures, optimization configurations, and training data~\cite{cherti2023reproducible, hoffmann2022training}, costing millions of GPU hours in total~\cite{nezhurina2025scaling, touvron2023llama}.
As such, it is no surprise that accurately forecasting a model's final performance before it finishes training is of palpable value: it can determine whether to stop a configuration early, decreasing the total training cost or enabling more ablations~\cite{domhan2015speeding}.
Prior work has studied how to forecast final performance from partially observed learning curves~\cite{swersky2014freeze,klein2017learning,baker2018accelerating,adriaensen2023efficient}. These approaches typically extrapolate scalar metrics such as accuracy or loss. However, aggregate performance provides an incomplete description of what a model learns. 
Two models with similar accuracy may make different predictions on individual examples or assign substantially different probabilities to them~\cite{fort2020deepensembleslosslandscape,hooker2019compressed}, and an average hides class-specific failures~\cite{parashar2024neglected,udandarao2024zeroshot}.
Thus, predicting final accuracy does not tell us how a model will behave when training is complete.

Forecasting a model's behavior across individual data points, however, is substantially more challenging than predicting an aggregate metric. A model's predictive behavior on a classification task consists of a probability distribution over classes for every input~\cite{mitchell1997machine}, yielding millions of quantities that evolve throughout training. Individual predictions can change considerably even as aggregate accuracy improves, and different training configurations may lead to distinct final behaviors. Nevertheless, prior work has observed that model outputs follow structured trajectories during training, with shared patterns across model architectures, tasks, and data distributions~\cite{mao2024training,ramesh2023picture,carroll2025dynamics}. Models of different sizes can follow similar trajectories at different rates~\cite{mao2024training}, and stronger models often learn examples in a similar order to weaker ones~\cite{hacohen2020agree}. However, these studies primarily characterize training dynamics retrospectively. Whether this structure can be used to forecast the final predictions of an unseen training run from its early checkpoints remains unexplored.

We introduce and study the problem of estimating the final predictive behavior of a model from its partial training trajectory. 
\textbf{To the best of our knowledge, we are the first to formulate this problem and demonstrate that such forecasting is \textit{feasible} at the level of individual examples}. 
We do this by first representing
a model through its \textit{function coordinates}~\cite{fort2020deepensembleslosslandscape, mao2024training, ramesh2023picture, carroll2025dynamics, oyama2025mapping},
denoted in our case by the centered log-ratio~\cite{aitchison1983principal} of its predicted class probabilities on a fixed evaluation set.
These coordinates provide a common representation of predictive behavior across architectures and training configurations.

We show that a simple reference non-parametric estimator~\cite{platzer2021local}, applied to coordinates, can exploit the structure of previously completed training trajectories to forecast the endpoint of a new run.
Specifically, we identify completed runs whose intermediate predictions resemble those of the new model, and use their subsequent changes in function space to estimate its final predictions. This allows us to predict the probability distribution of the final checkpoint on every evaluation example without completing the training run.
\textit{We do not claim the estimator is necessary or optimal; it is only used to demonstrate forecasting feasibility.}

We investigate the feasibility of function-space endpoint forecasting on vision encoders using 1,061 complete CLIP~\cite{radford2021learning} vision-encoder pretraining runs from~\cite{nezhurina2025scaling}, comprising more than 15,500 checkpoints across 13 Vision Transformer configurations~\cite{dosovitskiy2021image}. These runs span ViT-S through ViT-H, diverse optimization configurations, and three image-text
corpora: DataComp 1B~\cite{gadre2023datacomp}, DFN 2B~\cite{fang2023data}, and Re-LAION 2B EN~\cite{relaion2024}. We evaluate each checkpoint using a linear probe trained on ImageNet-1K~\cite{deng2009imagenet}, obtaining function coordinates over all 50,000 validation examples and 1,000 classes. 

\noindent\textbf{We study two forecasting settings.} 
First, we estimate the final predictions of \textit{unseen runs, using completed runs with the same architecture and pretraining dataset}. 
Second, we estimate the final predictions of \textit{larger architectures (ViT-B/L/H), using completed runs from smaller models (up to ViT-M) trained on the same dataset}. 

\noindent\textbf{Instance-level behavior estimation is possible.}
In both settings, from as early as 20\% of an unseen run's training, a simple non-parametric predictor well estimates the probability distributions its final checkpoint will assign to \textit{every input} in the validation set, 
even while the model undergoes substantial behavioral changes throughout its training.
Fig.~\ref{fig:teaser} illustrates this 
on a ViT-L/32 trained on DataComp 1B for 1.28B samples: 
at every percentile of the validation set, the KL divergence between the distribution predicted for its final checkpoint and the distribution that checkpoint actually assigns decreases as more of the trajectory is observed.
In contrast, the last observed checkpoint is a poorer representation of the final checkpoint until late in training.

\noindent\textbf{Aggregate metrics are competitively predictable.}
Function estimation is not the sole capability coordinates provide.
As estimated coordinates capture the \textit{full probability distribution for every input}, any performance metric is obtained from them \textit{for free}.
Function coordinates estimate aggregate metrics such as top-1 and per-class accuracy competitively with extrapolating each metric directly from its own learning curve, in as early as 20\% of training, and show that estimating finer-grained quantities, such as the class decision a final model makes on every image or its confusion matrix, \textit{is possible} from partial training trajectories.

Together, function coordinates offer a unified representation for predicting the behavior of models at the end of training: a single estimate of a model's final outputs yields both its instance-level behavior (i.e., its functional knowledge) and every metric computed from those outputs.
\section{Related work}
\label{sec:related_work}

\noindent\textbf{Forecasting model performance.}
Learning-curve extrapolation methods predict the remainder of a run's accuracy or loss curve from its partial training trajectory~\cite{domhan2015speeding, swersky2014freeze, adriaensen2023efficient, patel2026forecasting}, with several also leveraging previously observed curves from other models to do so~\cite{klein2017learning, baker2018accelerating, hu2026neural}.
Similarly, scaling laws relate a model's loss or accuracy to its size, data and compute~\cite{hoffmann2022training, cherti2023reproducible}, and are used to estimate the performance of larger models and compute budgets from smaller ones~\cite{nezhurina2025scaling, bhagia2025establishing, hu2024predicting}.
Beyond aggregate metrics, \cite{biderman2023emergent} forecast whether individual training sequences will be memorized by a fully trained language model from its earlier checkpoints or smaller models.
Yet, all of these works estimate scalar metrics or a single property of a model's training data.
In contrast, we estimate the probability distribution a final checkpoint assigns to \textit{every input} of a task, from which such metrics can be derived (Section~\ref{sec:aggregate_metrics}).

\noindent\textbf{Function space.}
Representing models by their outputs on a shared set of inputs is not new: \cite{fort2020deepensembleslosslandscape} concatenate the softmax outputs of a checkpoint over a set of examples, \cite{ramesh2023picture, mao2024training} embed checkpoints from the Bhattacharyya distances between their output distributions with InPCA~\cite{quinn2019visualizing}, and \cite{oyama2025mapping} represent language models by their log-likelihoods over a set of texts.
Such representations are standard for measuring functional similarity~\cite{klabunde2025similarity}, and have been used to infer how a model was trained~\cite{oh2018towards, li2023dream}, predict the benchmark scores of trained language models~\cite{oyama2025mapping} and study how training trajectories are organized~\cite{fort2020deepensembleslosslandscape, ramesh2023picture, mao2024training, carroll2025dynamics}.
Yet, all of these works study models \textit{in hindsight}, after their checkpoints have been trained.
In contrast, we leverage the structure they uncover to estimate the function coordinates of a final checkpoint \textit{before it is fully trained}.

\section{Methodology}
\label{sec:background}

We study whether the final predictions of a model can be estimated from its partial training trajectory and a collection of previously completed runs. We first define a common representation of model predictions, then introduce a simple estimator that uses the training trajectories of completed runs 
to forecast the endpoint of an unseen run.

\subsection{Problem formulation}
\label{sec:function_space}

\noindent\textbf{Function coordinates.}
We define a model's behavior with its outputs on a fixed evaluation set. Consider a classification task with $C$ classes and an evaluation set $X=\{x_1,\ldots,x_N\}$. Let $p_f^{(j)}(\cdot\mid x_i)$ denote the class probability distribution predicted by model $j$ on example $x_i$ at training fraction $f\in[0,1]$, where $f=1$ denotes the final checkpoint.
We represent each distribution using its centered log-ratio (CLR)~\cite{aitchison1983principal}:
$\operatorname{clr}(p)=\log p-\frac{1}{C}\sum_{c=1}^{C}\log p_c\,\mathbf{1},$
where $\mathbf{1}\in\mathbb{R}^C$ is the all-ones vector. 
For softmax probabilities, this is equivalent to subtracting the mean from the corresponding logits. This equation preserves the predicted distribution, which can be recovered by applying softmax.

Drawing on prior work~\cite{mao2024training,ramesh2023picture,carroll2025dynamics,oyama2025mapping,fort2020deepensembleslosslandscape}, we define the \textit{function coordinates} of model $j$ at training fraction $f$ as
$O_f^{(j)}=\left[\operatorname{clr}\left(p_f^{(j)}(\cdot\mid x_i)\right)\right]_{i=1}^{N}\in\mathbb{R}^{N\times C}$.
Since every checkpoint is evaluated on the same ordered examples and classes, these coordinates are aligned across models, independent of their architectures or training configurations~\cite{fort2020deepensembleslosslandscape,oyama2025mapping,geirhos2020beyond}.
Tracking $O_f^{(j)}$ throughout training gives us a trajectory in function space~\cite{mao2024training,ramesh2023picture,carroll2025dynamics}.
\textit{We do not claim that the CLR-based coordinate is necessary or the best function coordinate.
Our aim is solely to show that function estimation is possible with a function coordinate.}

\noindent\textbf{Endpoint forecasting.}
We assume access to a pool $\mathcal{D}$ of $D$ completed training runs, each with function coordinates recorded at intermediate checkpoints and at the end of training. A new model $h$, absent from this pool, has been trained only to a fraction $f<1$ of its intended training duration. We observe its function coordinates up to $f$ and seek an estimate $\hat O_1^{(h)}$ of its final coordinates $O_1^{(h)}$, without completing its training.

The prediction target is considerably richer than an aggregate metric: it contains the final class distribution for every evaluation example. A successful forecast consequently provides estimates of both individual predictions and aggregate performance measures computed from them.

\subsection{Forecasting from completed training runs}
\label{sec:estimation}

We hypothesize that if a completed run resembles a new model at the same training stage, its subsequent changes may provide useful information about how the new model's predictions will evolve~\cite{hacohen2020agree}.
We test this idea using a simple non-parametric estimator that is an instance of locally incremental analog forecasting~\cite{platzer2021local}, applied to trajectories in function space. 
It transfers the remaining changes of similar completed runs, and we refer to it as the \textit{delta estimator}.

\noindent\textbf{Identifying similar runs.}
For a new model $h$ observed at fraction $f$, we compare its coordinates $O_f^{(h)}$ with those of each completed run $j\in\mathcal D$ at the nearest corresponding training fraction. We assign each historical run a weight according to its Euclidean distance in function space:
\begin{equation}
    w_j
    =
    \frac{
        \exp\left(
        -\|O_f^{(h)}-O_f^{(j)}\|_2/\tau
        \right)
    }{
        \sum_{j'=1}^{D}
        \exp\left(
        -\|O_f^{(h)}-O_f^{(j')}\|_2/\tau
        \right)
    },
    \label{eq:weights}
\end{equation}
where $\tau$ controls the concentration of weights 
on
nearby runs.
We choose $\tau$ to obtain a specified weight perplexity,
\begin{equation}
    2^{H(w)}=P,
    \qquad
    H(w)=-\sum_{j=1}^{D}w_j\log_2 w_j,
\end{equation}
following the bandwidth-selection approach of t-SNE~\cite{vandermaaten2008visualizing}. The parameter $P$ controls the effective number of historical runs contributing to the estimate.

Distances are computed over the complete function coordinates. Thus, each historical run receives a single weight based on its predictions across all evaluation examples. Distances, therefore, preserve the shared structure of changes across inputs.

\noindent\textbf{Estimating the remaining change.}
For each completed run $j$, we calculate its remaining displacement in function space:
$\Delta_f^{(j)}=O_1^{(j)}-O_f^{(j)}$.
We then estimate the endpoint of the new model by adding a weighted combination of these displacements to its latest observed coordinates:
\begin{equation}
    \hat O_1^{(h)}
    =
    O_f^{(h)}
    +
    \sum_{j=1}^{D}
    w_j\Delta_f^{(j)}
    \label{eq:delta}
\end{equation}

The estimate combines two sources of information: the current predictions of the new model and how similar completed models subsequently changed. The first preserves information specific to the new run, while the second estimates its remaining evolution. A single set of weights is shared across all examples and classes.

This estimator requires no learned forecasting model or additional optimization. We use it to investigate whether the structure of completed training trajectories contains sufficient information to predict the endpoint of an unseen run.

\subsection{Smoothing training trajectories}
\label{sec:trajectory_smoothing}

Individual checkpoints provide noisy observations of a model's evolution. Stochastic optimization can produce fluctuations in predicted probabilities that might not reflect sustained changes in the model's behavior~\cite{mandt2017stochastic}. We therefore smooth each training trajectory using a causal exponential moving average~\cite{laine2017temporal}.

For successive checkpoint fractions $f^-$ and $f$, we compute smoothed coordinates
$\tilde O_f^{(j)}=\lambda\tilde O_{f^-}^{(j)}+(1-\lambda)O_f^{(j)}$,
initialized at the first available checkpoint, with $\lambda$ controlling the amount of smoothing.

We use the smoothed coordinates $\tilde O_f$ in Eqs.~\ref{eq:weights} and~\ref{eq:delta}, including the smoothed endpoints of completed pool runs. The resulting estimator uses the partial trajectory through its most recent smoothed coordinate. Smoothing is causal, so the estimate for a new run never uses checkpoints beyond the observed fraction $f$. All forecasts are evaluated against the actual, unsmoothed final checkpoint $O_1^{(h)}$.

\subsection{Computational considerations}
\label{sec:coordinate_computation}

Function coordinates are high-dimensional. For ImageNet-1K~\cite{deng2009imagenet}, each coordinate contains $50{,}000\times1{,}000=5\times10^7$ values. However, the estimator does not require an entire coordinate to reside in memory.
We compute distances between the new model and completed runs by accumulating squared differences over batches of evaluation examples. Once the weights $w_j$ are determined, endpoint predictions can be computed independently for each example using Eq.~\ref{eq:delta}. The procedure therefore requires only a batch of coordinates from each run at a time, without materializing the complete prediction matrix in memory.
Finally, we recover the predicted probability distributions by applying softmax to each estimated coordinate. These distributions support evaluation at several levels, including aggregate accuracy, per-class accuracy, confusion matrices, and individual class decisions.

\section{Experiments}
\label{sec:experiments}

We evaluate whether function coordinates can forecast the final predictive behavior of an unseen training run. Our experiments examine three aspects of this problem: the accuracy of instance-level forecasts early in training, their ability to generalize from smaller to larger architectures, and the extent to which predicted outputs recover aggregate and fine-grained performance metrics. 
We compare against estimators that use only completed historical runs (defined in Sec.~\ref{sec:exp_setup}) 
or the latest observed checkpoint, and against directly forecasting individual performance metrics.

\subsection{Setup}
\label{sec:exp_setup}

\noindent\textbf{Model suite.}
We study 1,061 CLIP~\cite{radford2021learning} vision-encoder pretraining runs from the scaling-law suite of~\cite{nezhurina2025scaling}, comprising more than 15,500 checkpoints. The runs span 13 Vision Transformer configurations, from ViT-S/14 to ViT-H/32, trained on 1.28M to 3B samples with different batch sizes, learning rates, and warmup schedules. Pretraining uses three image-text corpora: DataComp 1B~\cite{gadre2023datacomp}, DFN 2B~\cite{fang2023data}, and Re-LAION 2B EN~\cite{relaion2024}. Each run contains 10--48 checkpoints. We use the subset of checkpoints available in the public release at the time of experimentation; the original suite contains additional runs and checkpoints. Detailed model configurations and dataset breakdowns are provided in 
App.~\ref{app:model_coverage}.

\noindent\textbf{Task.}
We evaluate predictive behavior on ImageNet-1K~\cite{deng2009imagenet}, as it is both the standard for measuring general recognition capabilities in models and the suite's reference benchmark~\cite{nezhurina2025scaling}. 
While the models in the suite are CLIP-trained, we aim to study the capabilities of the vision-encoder alone.
For each checkpoint, we freeze the vision encoder and train a linear classifier on its unnormalized final-layer features. Every classifier uses the same randomly selected 100 images per class from the ImageNet training set (100,000 images total). We optimize cross-entropy with an $\ell_2$ penalty of $\beta=10^{-4}$ using L-BFGS~\cite{paszke2019pytorch,liu1989limited}, with a strong-Wolfe line search, learning rate 1.0, history size 10, gradient tolerance $10^{-4}$, and at most 1,000 iterations. We then collect predictions on the 50,000-image validation set, obtaining a $50{,}000\times1{,}000$ function coordinate for each checkpoint, as defined in Sec.~\ref{sec:function_space}.

\noindent\textbf{Reference estimators.}
We compare the delta estimator 
against two reference points that each use one of the two sources of information it combines.
The \textit{pool mean} predicts the average endpoint coordinate of completed runs, ignoring the new model's partial trajectory. 
It tests whether new runs behave like the average historical endpoint.
The \textit{last observed checkpoint} uses the new model's 
latest
predictions as its endpoint estimate. It measures how much a model's predictions continue to change after the observed training fraction. 
We also compare against \textit{direct metric estimation}, which applies the same delta estimator to the learning curve of an individual performance metric, such as accuracy~\cite{domhan2015speeding}.

\noindent\textbf{Hyperparameters.}
We select all hyperparameters using completed pool runs, without access to the held-out runs' future checkpoints. The smoothing coefficient $\lambda\in\{0.0,0.05,0.1,\ldots,0.9\}$ minimizes one-step-ahead prediction error on pool trajectories. The delta estimator's perplexity is selected from $P\in\{1.5,2,3,5,8,12,20,30,50\}$ through leave-one-out cross-validation over completed runs, using a fixed random subset of five ImageNet examples per class. 
For all function-coordinate forecasts we select $P$ once according to the KL divergence metric, and use the resulting value for \textit{all} associated experiments.
We report the selected $P$ and $\lambda$ values for each configuration over both settings in App.~\ref{app:p_per_metric} and~\ref{app:smoothing} respectively.
We additionally report results with selecting $P$ separately for each evaluation metric in 
App.~\ref{app:p_per_metric}: \textit{overall performance may improve, though maximizing it
is not the purpose of this work}.

\noindent\textbf{Evaluation metrics.}
We first measure the quality of predicted output distributions using the mean KL divergence between the final checkpoint and its forecast:
$D_{\mathrm{KL}}=\frac{1}{N}\sum_{i=1}^{N}\mathrm{KL}\left(p^{*}_i \,\|\, \hat p_i\right)$,
where $p_i^{*}$ is the final checkpoint's probability distribution on example $i$, and $\hat p_i$ is the distribution recovered from its estimated function coordinates.

We additionally evaluate four quantities derived from the predictions: absolute error in top-1 accuracy, mean absolute error in per-class accuracy, total variation between row-normalized confusion matrices, and the fraction of examples on which the forecast and final checkpoint disagree in their top-1 prediction. The first two measure aggregate performance; the latter two examine class-level confusion patterns and individual decisions.

\subsection{Evaluation settings}
\label{sec:settings}

We evaluate endpoint forecasting in two settings that differ in the information available from prior completed runs.

\noindent\textbf{Setting 1: Unseen runs with a shared architecture and dataset.}
We estimate the endpoint of new training runs using completed runs with the same architecture and pretraining dataset. We consider all nine combinations of three datasets (DataComp 1B, DFN 2B, and Re-LAION 2B EN) and the three most common architectures in the suite (ViT-S/32, ViT-S/16, and ViT-M/32). Within each combination, we randomly divide complete training runs into an 80\% historical pool and a 20\% held-out set. No checkpoint from a held-out run appears in the historical pool. This setting tests whether training dynamics are sufficiently consistent across optimization configurations to forecast the behavior of a new run. The split sizes are reported in 
Tab.~\ref{tab:iclr_breakdown}.

\noindent\textbf{Setting 2: Unseen larger architectures.}
We next evaluate whether trajectories from smaller models can forecast the endpoints of larger ones. For each pretraining dataset, we construct a historical pool containing runs up to ViT-M and hold out all ViT-B, ViT-L, and ViT-H runs. 
This setting is particularly challenging because larger models can traverse similar function-space trajectories at different rates~\cite{mao2024training}. We report the DataComp 1B results in the main text, with additional results on DFN 2B and Re-LAION 2B EN in 
App.~\ref{app:more_experiments}. 

\noindent\textbf{Scope of comparison.}
We solely aim to demonstrate that endpoint forecasting in function space is feasible, rather than propose an estimator.
As such, the delta estimator and references are deliberately simple.
The pool mean weights all completed pool runs uniformly, while the delta estimator weights them by function-space similarity and combines their remaining changes linearly.
\textit{Nothing aside from the coordinates themselves is taken into account during estimation.}
A systematic study that leverages other available run metadata in the estimators is left to future work.

\noindent\textbf{Evaluation protocol.}
For every held-out run, we forecast its endpoint after observing fractions $f\in\{0.1,0.2,\ldots,0.9$ $\}$ of training. Historical runs are matched using the checkpoint nearest to the same normalized training fraction. We compare each forecast against the actual final checkpoint and report means and standard errors across held-out runs.

\subsection{Forecasting instance-level predictions}
\label{sec:kl_divergence}

\begin{figure*}[t]
    \vspace{-0.5em}
    \centering
    \includegraphics[width=0.95\textwidth]{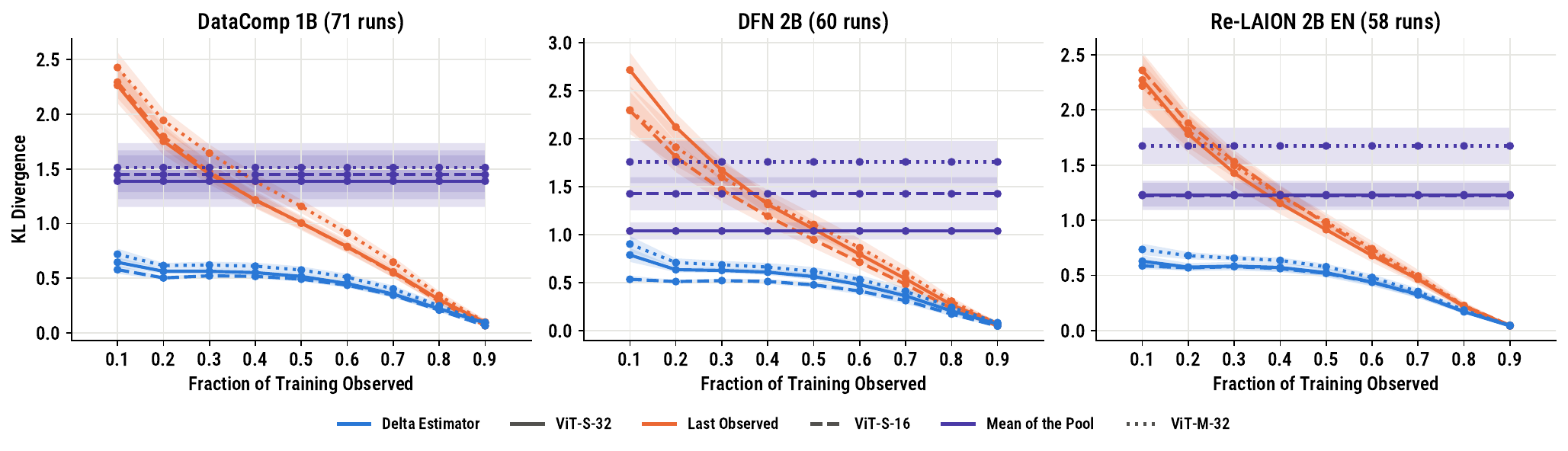}
    \caption{
    \textbf{A final checkpoint's distribution on every input is estimable from early training (Setting 1).}
        KL divergence between the final checkpoint's distribution and the estimated distribution, averaged over all 50K validation samples, against the fraction of training observed, across each dataset. 
        Colors are estimators and line styles are architectures.
        Lines show means over held-out runs with shaded standard errors.
        The delta estimator is far below the last observed checkpoint from 10\% on, meeting it only at the end of training.
    }
    \label{fig:iclr_kl}
    \vspace{-0.5em}
\end{figure*}

\begin{figure}[t]
    \centering
    \includegraphics[width=0.8\linewidth]{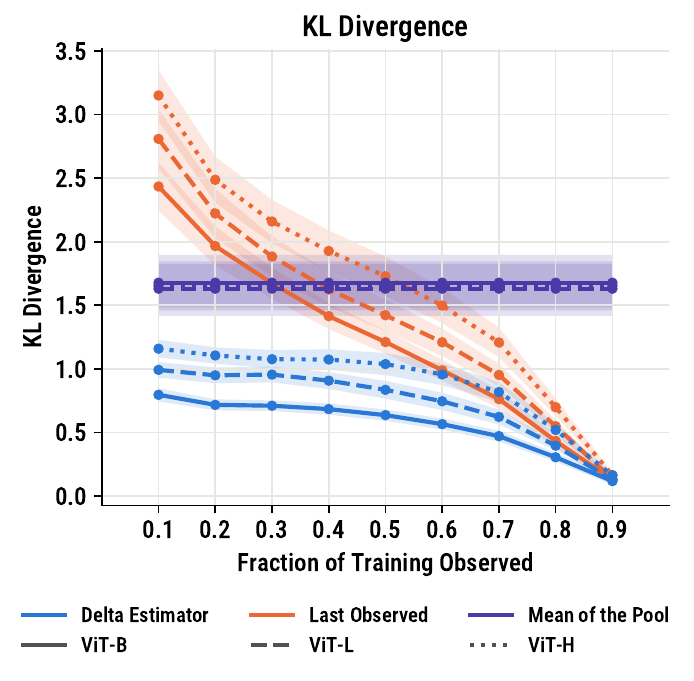}
    \caption{
    \textbf{The same holds for architectures larger than any in the pool (Setting 2, DataComp 1B).}
    KL divergence from the final checkpoint's distribution to each estimate, averaged over inputs, for held-out ViT-B/L/H runs estimated from a pool of ViT-S/M runs.
    Colors are estimators and line styles are architectures.
    Lines are means over held-out runs with shaded standard errors.
    }
    \label{fig:setting1_kl}
    \vspace{-1.0em}
\end{figure}

We first examine whether a model's final probability distributions can be estimated from its early training checkpoints. Figs.~\ref{fig:iclr_kl} and~\ref{fig:setting1_kl} report the mean KL divergence to the final checkpoint as increasingly large fractions of training are observed.

\noindent\textbf{Final predictions are predictable early in training.}
In Setting 1, the delta estimator achieves approximately 0.5--0.7 nats of KL divergence after observing only 20\% of a held-out run. The last observed checkpoint is substantially farther from the endpoint, with approximately 1.8--2.1 nats of divergence at the same training fraction. Its predictions approach the final distributions gradually, reaching below approximately 0.5 nats only after approximately 70--80\% of training. In contrast, forecasts with the delta estimator remain closer to the endpoint throughout most of training, with the two approaches converging only near completion.

The historical pool mean also provides a poor forecast, with approximately 1.0--1.8 nats of divergence across the evaluated settings. 
Thus, neither the average behavior of previously completed models nor the current predictions of a partially trained model are sufficient on their own. Combining the two sources of information through the remaining changes of similar completed runs produces substantially better endpoint estimates.

A useful comparison is the amount of additional training required to obtain a similarly accurate prediction. 
\textbf{At 20\% of training, the estimator achieves roughly the same KL divergence as the model's own checkpoint after approximately 70\% of training.} This illustrates how historical training trajectories can provide information about changes that have not yet occurred in the new run.

\noindent\textbf{Forecasting transfers across model scales.}
The same pattern holds when the historical pool contains only smaller architectures (Setting 2). At 20\% of training, the delta estimator achieves approximately 0.7--1.1 nats of KL divergence for the larger held-out models on DataComp 1B. Despite the differences in architecture size and training dynamics, the remaining changes observed in smaller models provide useful information about the endpoints of larger ones.
Forecasting is less accurate than in the matched-architecture setting, as expected from the greater differences between historical and held-out runs. Nevertheless, the delta estimator improves substantially over the latest observed checkpoint throughout most of training. These results show that function-space endpoint forecasting is feasible even when no completed run from the target architecture is available.

The delta estimator uses the partial trajectory through its latest smoothed coordinate. Its success shows that useful endpoint information can be recovered without explicitly modeling the complete sequence of earlier changes.

\begin{figure*}[t]
    \centering
    \includegraphics[width=\textwidth]{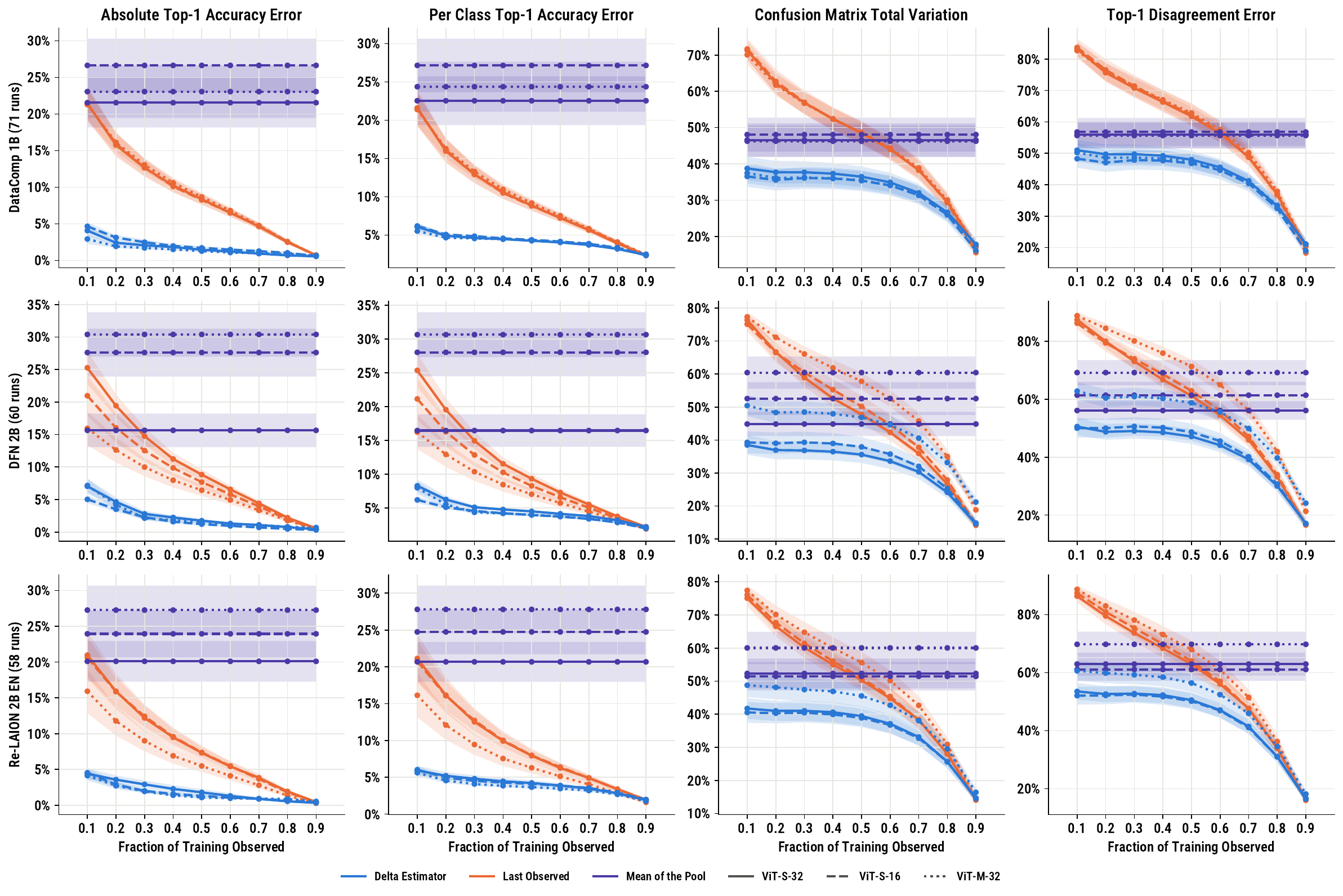}
    \caption{
    \textbf{
    A final checkpoint's performance on four metrics is derived from its estimated coordinate throughout training, to different degrees (Setting 1).
    }
    From left to right: absolute error in accuracy, mean absolute error in per-class accuracy, total variation between confusion matrices, and the proportion of inputs on which the estimated and actual top-1 decisions disagree, for the final checkpoint's distribution on the ImageNet-1K~\cite{deng2009imagenet} validation set.
    Rows are pretraining datasets, colors are estimators and line styles are architectures.
    Lines are means over held-out runs with shaded standard errors.
    Accuracy and per-class accuracy are within a few points from 20\% of training. 
    The confusion matrix and per-input decisions remain far from the final checkpoint until late in training but a non-parametric estimator is sufficient to estimate each better than either reference (mean of the pool and last observed checkpoint) throughout, matching at the end.
    }
    \label{fig:setting1_predictions}
    \vspace{0.8em}
    \includegraphics[width=\textwidth]{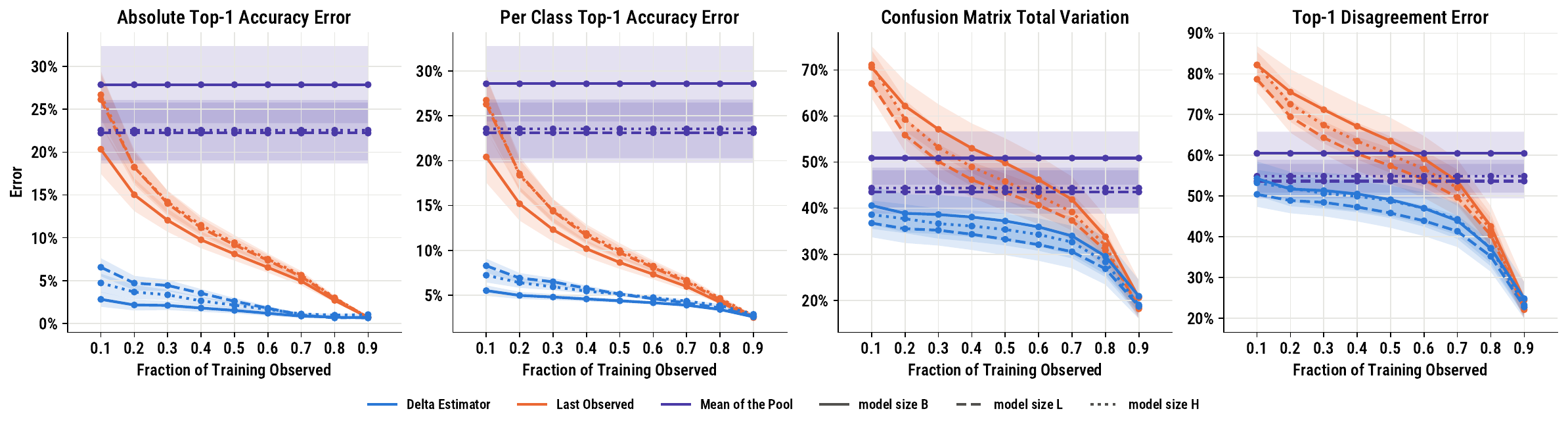}
    \caption{
    \textbf{The same four metrics for held-out ViT-B/L/H runs, derived from coordinates estimated from a pool of ViT-S/M runs (Setting 2, DataComp 1B).}
    Accuracy and per-class accuracy are recovered early, while a non-parametric estimator is sufficient to better estimate per-input decisions than the reference estimators.
    Fig.~\ref{fig:setting2_predictions_with_differences_dc1b} in App.~\ref{app:setting2_predictions_with_differences} shows a clearer view highlighting performance differences with each estimator.
    We follow the style of Fig.~\ref{fig:setting1_predictions} here for style-consistency.
    }
    \label{fig:setting2_predictions}
    \vspace{-5pt}
\end{figure*}

\subsection{Aggregate and fine-grained performance}
\label{sec:aggregate_metrics}

Predicting the final output distributions provides a common representation from which multiple evaluation metrics can be computed. We examine whether these derived metrics accurately reflect the final checkpoint's performance and compare them with forecasting each metric directly.

\noindent\textbf{Aggregate performance can be estimated from predicted outputs.}
Figs.~\ref{fig:setting1_predictions} and~\ref{fig:setting2_predictions} report errors in accuracy, per-class accuracy, confusion matrices, and instance-level top-1 predictions across training fractions. 
We find that function-coordinate forecasts provide useful estimates of final accuracy and per-class accuracy after observing as little as 20\% of training, in both settings.

The forecasts also capture aspects of predictive behavior 
not represented by aggregate accuracy. We estimate the final checkpoint's confusion matrix and individual class decisions from the same output-space representation. 
Although confusion matrices and individual class decisions are harder to predict than aggregate accuracy, function-coordinate estimates outperform the reference estimators across most training stages. This shows that historical trajectories provide information about the final model's individual decisions beyond what can be inferred from its current predictions or the average behavior of completed models.

\noindent\textbf{Competing with direct metric extrapolation.}
Accuracy and per-class accuracy can also be forecast directly from their learning curves. To isolate the contribution of predicting full output distributions, we apply the same delta estimator to each metric's trajectory and compare it with the corresponding metric derived from predicted function coordinates.
Estimating the confusion matrix or instance-level decisions requires a model's outputs at every input---a function coordinate.

\noindent\textit{Note: this comparison favors direct estimation.
Each direct estimate uses the $P$ selected for its own metric, whereas the function-coordinate forecast uses the single $P$ selected on KL divergence.
Selecting $P$ per metric for the coordinate as well can narrow the gap (App.~\ref{app:p_per_metric}).}
 
\begin{figure}[t]
    \centering
    \includegraphics[width=1.0\linewidth]{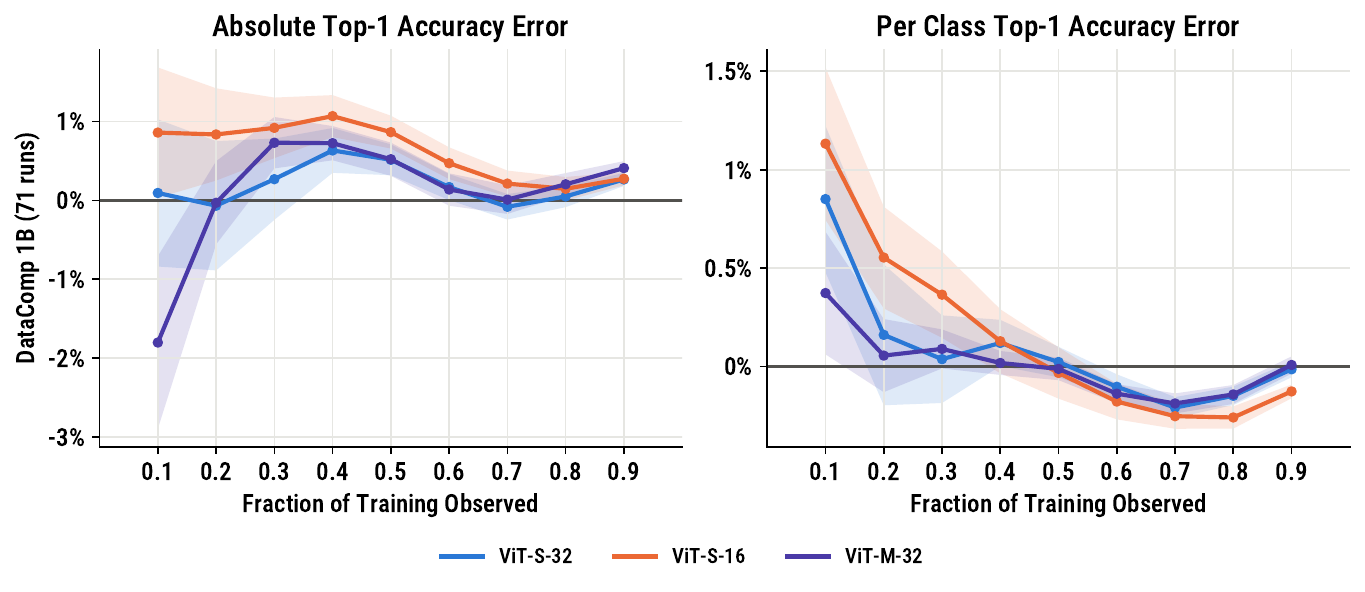}
    \caption{
    \textbf{Against estimating (per-class) accuracy metrics directly, the coordinate is approximately within a point (Setting 1, DataComp 1B~\cite{gadre2023datacomp}).}
    Each panel plots the error of estimating a final checkpoint's performance on a metric by deriving it from the estimated coordinate minus the error of predicting it directly  from its own sequence (Sec.~\ref{sec:aggregate_metrics}). 
    Negative values favor the coordinate.
    Colors are architectures, bands standard errors over held-out runs. 
    }
    \label{fig:setting1_comparisons}
    \vspace{-0.65em}
\end{figure}

\begin{figure}[t]
    \centering
    \includegraphics[width=1.0\linewidth]{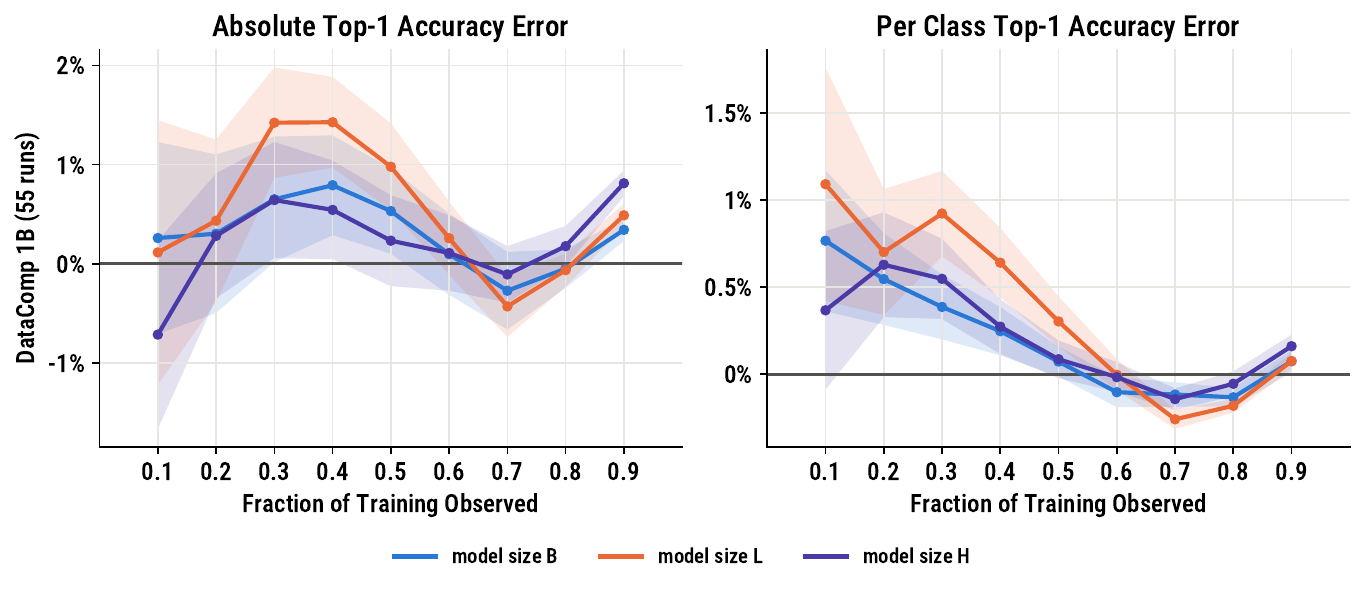}
    \caption{
    \textbf{For larger architectures than the pool, direct estimation is marginally better on (per-class) accuracy until later-training (Setting 2, DataComp 1B).}
    Plots are identical in format to Fig.~\ref{fig:setting1_comparisons}. 
    Negative values favor the coordinate. Colors are held-out architectures, bands standard errors. 
    The bottom of standard errors across all architectures are at most 1.0\%, indicating coordinate estimation is \textit{competitive} to directly estimating each metric.
    }
    \label{fig:setting2_comparisons}
    \vspace{-1.5em}
\end{figure}

Figs.~\ref{fig:setting1_comparisons} and~\ref{fig:setting2_comparisons} report the difference in estimation error between these approaches on DataComp 1B. 
In Setting 1, function-coordinate forecasting is competitive with direct metric estimation throughout training. Its accuracy error is at most $\approx$~1.1 points higher during intermediate training stages, and its per-class accuracy error is approximately one point higher at the earliest stage. For much of the remaining trajectory, the standard-error intervals are near zero.

In Setting 2, direct metric estimation follows a similar trend throughout training.
The differences remain small, despite the coordinate forecast solving a substantially richer prediction problem.
Forecasting function coordinates therefore provides estimates of aggregate performance comparable to those obtained by directly forecasting the metrics themselves, while also supporting analysis of individual predictions and confusion patterns.

Additional comparisons on DFN 2B and Re-LAION 2B EN are provided in App.~\ref{app:direct_comparisons}. 
Together, these findings establish that forecasting final predictive behavior is feasible across training configurations and model scales. 
A function-space forecast estimates the final model's behavior at a level of detail unavailable from aggregate learning curves alone.

\noindent\textbf{Compute.}
Training the linear probes across all checkpoints required eight weeks on a node with eight 80GB A100 GPUs. Endpoint forecasting experiments were conducted on two 48GB L40S GPUs.

\section{Discussion}
\label{sec:discussion}

\noindent\textbf{Limitations.}
Our purpose is to demonstrate that estimating a model's functional knowledge on a task at the end of its training from its partial trajectory is feasible, and we do so by showing there exists a coordinate and simple estimator to do so across two realistic pretraining regimes. 
Yet, the scope of our demonstration has limits.
\textit{We analyzed forecasting on a single task:}
All our experiments study behavior on ImageNet-1K~\cite{deng2009imagenet}, through a linear probe on frozen features.
It is the de facto standard for measuring a vision model's general recognition capability and the reference benchmark for every model in the suite we used~\cite{nezhurina2025scaling}, but function behavior on other tasks is worth studying in future work. 
Doing so is a commitment, as probing our checkpoints on ImageNet-1K alone took eight weeks with our compute.
\textit{Beyond a single architecture:}
The models we used are restricted to the ViT~\cite{dosovitskiy2021image} architecture available in the model suite~\cite{nezhurina2025scaling}.
Moreover, all the models we used were trained with linear warmup followed by the cosine decay schedule.
It would be particularly exciting to study whether the same predictability holds beyond ViTs, or even across other 
learning rate schedules (e.g., constant learning rate).
\textit{Improving forecasting quality:}
Both the coordinate and delta estimator were chosen for simplicity rather than designed for optimal reconstructive capability. 
Better choices of either are natural next steps, and what we show is a lower bound on what the representation supports.

\noindent\textbf{Conclusion.}
We study whether it is feasible to estimate a model's final functional knowledge on a task from its partial training trajectory.
Across two realistic pretraining settings created from the full training runs of over 1,000 CLIP ViT models of varying size trained across three pretraining corpora, we answer in the affirmative with a representation constructed from a model's outputs on task data---termed function coordinates.
From 20\% of a run's training, a simple non-parametric estimator over these coordinates estimates the probability distribution its final checkpoint assigns to every input as closely in KL divergence as the run's own checkpoint does at 
approximately 70\%, and
aggregate metrics derived from these estimates are competitive with estimating them directly.

\section{Acknowledgments}
\label{sec:acknowledgments}
This work is supported by an NSF Graduate Research Fellowship and a Google PhD Fellowship, as well as NSF grants \#2622839 and \#2403297.

{
    \small
    \bibliographystyle{ieeenat_fullname}
    \bibliography{main}
}

\clearpage
\setcounter{page}{1}
\counterwithin{figure}{section}
\counterwithin{table}{section}
\renewcommand{\thefigure}{\thesection\arabic{figure}}
\renewcommand{\thetable}{\thesection\arabic{table}}
\setcounter{table}{0}
\setcounter{figure}{0}
\maketitlesupplementary
\appendix                 

\section{Model suite and experimental splits}
\label{app:model_coverage}
In this section, we break down our model suite and experimentation settings in detail.

\noindent\textbf{Suite breakdown.}
Tab.~\ref{tab:training_configurations} provides a complete overview of the model configurations spanning the publicly available runs at time of experimentation from our utilized suite~\cite{nezhurina2025scaling}. 
It shows the range of configurations within each factor (rows), across all pretraining corpora (columns).
Models span a diverse range of training configurations.
We refer readers to~\cite{nezhurina2025scaling} for more information regarding training.

\begin{table}[h]
\centering
\small
\caption{
\textbf{Overview of all publicly available run configurations in the model suite we used~\cite{nezhurina2025scaling}.}
Runs are described according to their pretraining dataset (columns), and different configuration factors (rows).
Overall, runs are trained over diverse training configurations.
The total runs of each dataset are captured by the bottom row, with the total number of checkpoints across all runs in the dataset in parentheses.
The last column captures the full range for each factor across all datasets.
}
\label{tab:training_configurations}

\resizebox{\linewidth}{!}{
\begin{tabular}{r|lll|l}
\toprule
\rowcolor{gray!10}\textbf{Factor} &
\multicolumn{1}{c}{\textbf{DataComp 1B}} &
\multicolumn{1}{c}{\textbf{DFN 2B}} &
\multicolumn{1}{c|}{\textbf{Re-LAION 2B EN}} &
\multicolumn{1}{c}{\textbf{All}} \\
\midrule

\cellcolor{gray!10}
\textbf{Architecture} & ViT-S/14 -- ViT-H/32 & ViT-S/16 -- ViT-H/14 & ViT-S/16 -- ViT-H/14 & ViT-S/14 -- ViT-H/32 \\
\cellcolor{gray!10}
\textbf{Parameters} & 22M -- 632M & 22M -- 632M & 22M -- 632M & 22M -- 632M \\
\cellcolor{gray!10}
\textbf{Training Samples} & 1.28M -- 3B & 1.28M -- 3B & 1.28M -- 3B & 1.28M -- 3B \\
\cellcolor{gray!10}
\textbf{Checkpoints in Run} & 10 -- 48 & 10 -- 48 & 10 -- 48 & 10 -- 48 \\
\cellcolor{gray!10}
\textbf{Batch Size} & 512 -- 91136 & 64 -- 90112 & 64 -- 180224 & 64 -- 180224 \\
\cellcolor{gray!10}
\textbf{Learning Rate} & 1e-4 -- 4e-3 & 5e-05 -- 4e-3 & 5e-05 -- 2e-3 & 5e-05 -- 4e-3 \\
\cellcolor{gray!10}
\textbf{Warmup Steps} & 1000 -- 15000 & 500 -- 10000 & 500 -- 10000 & 500 -- 15000 \\

\midrule
\cellcolor{gray!10}
\textbf{Runs (checkpoints)} & 433 (6658) & 329 (4682) & 299 (4264) & 1061 (15604) \\
\bottomrule

\end{tabular}
}
\end{table}

\noindent\textbf{Per-dataset breakdowns.}
Tabs.~\ref{tab:datacomp_models}--\ref{tab:relaion_models} further break down the suite runs according to their architecture size and total samples each observes during training, across each dataset.
Rows depict architecture size, while columns are the total samples seen during training, for all datasets.
Each cell lists the total runs of a specified architecture / samples seen pair, and ``--'' indicates that no run exists. 
As evident from the tables, the runs span a diverse distribution over pairs, and are very long-tailed: the smallest architectures form the bulk of the suite, while larger architectures rarely have more than a single run within each total samples seen setup.
DataComp 1B~\cite{gadre2023datacomp} (Tab.~\ref{tab:datacomp_models}) accounts for the largest set of suite runs, and is the most varied: all 13 architecture sizes have at least one run, and most sizes have runs over each samples seen. 
DFN 2B~\cite{fang2023data} (Tab.~\ref{tab:dfn_models}) makes up the second largest run set, and consists of fewer architecture sizes. 
Yet, nearly every architecture size and samples seen pair has a run. 
In contrast, Re-LAION 2B EN~\cite{relaion2024} (Tab.~\ref{tab:relaion_models}) comprises the fewest number of runs: it contains just four architectures (no base or large sizes), and the largest is narrowly distributed over two samples seen ranges.

\begin{table}[h]
\centering
\small
\caption{
\textbf{Overview of runs trained on DataComp 1B~\cite{gadre2023datacomp}.}
Rows denote a run's architecture size, columns are its total samples seen during training, and elements are total runs within each pair.
``--'' indicates no run exists for the pair.
}
\label{tab:datacomp_models}
\resizebox{\linewidth}{!}{
\begin{tabular}{lrrrrrrrrrrr}
\toprule
 & \textbf{1.28M} & \textbf{3M} & \textbf{6.4M} & \textbf{12.8M} & \textbf{30M} & \textbf{64M} & \textbf{128M} & \textbf{300M} & \textbf{640M} & \textbf{1.28B} & \textbf{3B} \\
\midrule
\textbf{ViT-S/14} & 1 & 1 & 1 & 1 & 1 & -- & 1 & 1 & -- & 1 & 1 \\
\textbf{ViT-S/16} & 10 & 6 & 16 & 12 & 6 & 17 & 9 & 6 & -- & 17 & 1 \\
\textbf{ViT-S/32} & 10 & 6 & 16 & 12 & 6 & 28 & 9 & 5 & 20 & 18 & 1 \\
\textbf{ViT-M/16} & 1 & 1 & 1 & 1 & 1 & 1 & 1 & 1 & 1 & 1 & 1 \\
\textbf{ViT-M/32} & 10 & 6 & 16 & 12 & 6 & 26 & 9 & 4 & 20 & 17 & 1 \\
\textbf{ViT-B/14} & 1 & 1 & -- & 1 & 1 & -- & 1 & 1 & -- & 1 & 1 \\
\textbf{ViT-B/32} & -- & 1 & 4 & -- & -- & -- & -- & -- & -- & -- & -- \\
\textbf{ViT-L/14} & -- & -- & -- & -- & -- & -- & -- & -- & -- & -- & 1 \\
\textbf{ViT-L/16} & 1 & 1 & 1 & 1 & 1 & 1 & 1 & 1 & 1 & -- & 1 \\
\textbf{ViT-L/32} & 1 & 1 & 1 & 1 & 1 & 1 & 1 & 1 & 1 & 1 & 1 \\
\textbf{ViT-H/14} & -- & -- & -- & -- & -- & -- & -- & -- & -- & 1 & 1 \\
\textbf{ViT-H/16} & 1 & 1 & 1 & 1 & 1 & 1 & 1 & 1 & 1 & -- & -- \\
\textbf{ViT-H/32} & 1 & 1 & 1 & 1 & 1 & 1 & 1 & 1 & 1 & -- & -- \\
\bottomrule
\end{tabular}
}
\end{table}
\begin{table}[h]
\centering
\small
\caption{
\textbf{Overview of runs trained on DFN 2B~\cite{fang2023data}.}
This table follows identical formulation to Tab.~\ref{tab:datacomp_models}.
Note the fewer architecture sizes in this table, as DFN 2B runs in the suite consist of just these sizes.
}
\label{tab:dfn_models}
\resizebox{\linewidth}{!}{
\begin{tabular}{lrrrrrrrrrrr}
\toprule
 & \textbf{1.28M} & \textbf{3M} & \textbf{6.4M} & \textbf{12.8M} & \textbf{30M} & \textbf{64M} & \textbf{128M} & \textbf{300M} & \textbf{640M} & \textbf{1.28B} & \textbf{3B} \\
\midrule
\textbf{ViT-S/16} & 29 & 10 & 8 & 8 & 11 & 6 & 11 & 4 & 12 & -- & -- \\
\textbf{ViT-S/32} & 29 & 10 & 8 & 8 & 12 & 5 & 12 & 4 & 12 & -- & -- \\
\textbf{ViT-M/32} & 29 & 10 & 8 & 8 & 12 & 5 & 12 & 4 & 12 & -- & -- \\
\textbf{ViT-B/32} & 1 & -- & 1 & 1 & 1 & -- & 1 & 1 & 1 & -- & 1 \\
\textbf{ViT-L/14} & 1 & 1 & 1 & 1 & 1 & -- & 4 & 2 & 1 & 1 & -- \\
\textbf{ViT-H/14} & 1 & 1 & 1 & 1 & 1 & 1 & 1 & 1 & 1 & -- & -- \\
\bottomrule
\end{tabular}
}
\end{table}
\begin{table}[h]
\centering
\small
\caption{
\textbf{Overview of runs trained on Re-LAION 2B EN~\cite{relaion2024}.}
This table has the same structure as Tab.~\ref{tab:datacomp_models}.
The runs trained on this dataset from the suite consist of just four architecture sizes.
}
\label{tab:relaion_models}
\resizebox{\linewidth}{!}{
\begin{tabular}{lrrrrrrrrrrr}
\toprule
 & \textbf{1.28M} & \textbf{3M} & \textbf{6.4M} & \textbf{12.8M} & \textbf{30M} & \textbf{64M} & \textbf{128M} & \textbf{300M} & \textbf{640M} & \textbf{1.28B} & \textbf{3B} \\
\midrule
\textbf{ViT-S/16} & 29 & 10 & 8 & 8 & 12 & 6 & 11 & 4 & 4 & 2 & 3 \\
\textbf{ViT-S/32} & 29 & 10 & 8 & 8 & 12 & 5 & 11 & 4 & 4 & 6 & 3 \\
\textbf{ViT-M/32} & 29 & 10 & 8 & 8 & 12 & 4 & 12 & 4 & 4 & 3 & 3 \\
\textbf{ViT-H/14} & -- & -- & -- & 4 & -- & -- & -- & 1 & -- & -- & -- \\
\bottomrule
\end{tabular}
}
\end{table}

\noindent\textbf{Setting splits.}
Tabs.~\ref{tab:iclr_breakdown} and~\ref{tab:setting1} show the number of runs
within each split, for each setting described in Sec.~\ref{sec:settings}.
Tab.~\ref{tab:iclr_breakdown} shows the run distribution for each dataset (rows) / architecture (columns) pair, within the pool and heldout set (sub-rows) respectively for Setting 1. 
As is shown in the table, runs were split approximately 80\%/20\% into pool and heldout sets.
Tab.~\ref{tab:setting1} shows the runs within the pool and heldout sets for Setting 2.
Rows are dataset, while the pool and heldout set span the columns. 
Architecture size is shown in sub-columns, for the pool and heldout sets respectively, with total runs
for each dataset / size pair. 
We split runs purely according to size in this setting. 
As a result, each dataset exhibits a different distribution within the pool and heldout sets according to what runs are publicly available in the suite~\cite{nezhurina2025scaling}.

\noindent\textbf{Suite run accuracies.}
Tab.~\ref{tab:accuracy_breakdown} shows the endpoint accuracies achieved by runs of architecture size / dataset pairs on the ImageNet-1K~\cite{deng2009imagenet} validation set, following our linear probe specified in Sec.~\ref{sec:exp_setup}.
We report the median accuracy of all runs in each pair, with min--max in parentheticals.

\begin{table}[H]
\centering
\small
\caption{
\textbf{Setting 1 run splits across each dataset and architecture size.}
Rows first specify the pretraining dataset, then the number of runs within each split (pool and heldout).
Columns are architecture sizes.
Note: \textit{at the time we designed these splits, one checkpoint from each of two runs---a run with (Re-LAION 2B, ViT-S/32) and one with (DFN 2B, ViT-M/32)---was not downloaded properly, and we opted to exclude both runs from this setting. 
However, this issue was resolved before conducting Setting 2, and hence they were included there.
All results reported for this setting are obtained with these splits, which cover 949/951 eligible runs, and we make our feasibility claims in this setting over these sets.
}
}
\label{tab:iclr_breakdown}
\resizebox{\linewidth}{!}{
\begin{tabular}{lr|c|c|c}
\toprule
\rowcolor{gray!10} \textbf{Dataset} & \textbf{Split} & \textbf{ViT-S/32} & \textbf{ViT-S/16} & \textbf{ViT-M/32} \\
\midrule
\multirow{2}{*}{\textbf{DataComp 1B}} & Pool & 105 & 80 & 102 \\
& Heldout & 26 & 20 & 25 \\
\midrule
\multirow{2}{*}{\textbf{DFN 2B}} & Pool & 80 & 79 & 79 \\
& Heldout & 20 & 20 & 20 \\
\midrule
\multirow{2}{*}{\textbf{Re-LAION 2B EN}} & Pool & 79 & 78 & 78 \\
& Heldout & 20  & 19  & 19  \\
\bottomrule
\end{tabular}
}
\end{table}
\newcommand{\ck}[1]{{\tiny(#1)}}

\begin{table}[H]
\centering
\small
\caption{
\textbf{Setting 2 run splits for measuring predictive capabilities on models with larger sizes (ViT-B/L/H) from a pool of smaller sizes (ViT-S/M) across each dataset.}
We show the number of runs in the pool and heldout sets. 
}
\label{tab:setting1}
\resizebox{\linewidth}{!}{
\begin{tabular}{r|cc|ccc}
\toprule
\rowcolor{gray!10} & \multicolumn{2}{c|}{\textbf{Pool}} & \multicolumn{3}{c}{\textbf{Heldout}} \\
\rowcolor{gray!10} \textbf{Dataset} & \textbf{ViT-S} & \textbf{ViT-M} & \textbf{ViT-B} & \textbf{ViT-L} & \textbf{ViT-H} \\
\midrule
\textbf{DataComp 1B} & 240 & 138 & 13 & 22 & 20 \\
\midrule
\textbf{DFN 2B} & 199 & 100 & 8 & 13 & 9 \\
\midrule
\textbf{Re-LAION 2B EN} & 197 & 97 & -- & -- & 5 \\
\bottomrule
\end{tabular}
}
\end{table}
\begin{table}[h]
\centering
\small
\caption{
\textbf{Overview of final checkpoint accuracies achieved by runs of given architecture sizes pretrained on each dataset.}
Rows are architecture sizes of runs in the model suite we use, while columns are datasets used to train the runs.
Cells show the median val accuracy achieved on ImageNet~\cite{deng2009imagenet} with our linear probe (following the protocol in Sec.~\ref{sec:exp_setup}), with min-max accuracies over all runs of the pair in parentheses.
``--'' indicates no run exists for the pair.
}
\label{tab:accuracy_breakdown}
\resizebox{\linewidth}{!}{
\begin{tabular}{l|ccc}
\toprule
\rowcolor{gray!10} \textbf{Architecture} & \textbf{DataComp 1B} & \textbf{DFN 2B} & \textbf{Re-LAION 2B EN} \\
\midrule
\textbf{ViT-S/14} & 41.7 \ck{13.0--69.3} & -- & -- \\
\textbf{ViT-S/16} & 41.1 \ck{05.6--68.9} & 31.0 \ck{06.3--66.7} & 29.4 \ck{05.6--67.1} \\
\textbf{ViT-S/32} & 39.4 \ck{02.8--61.7} & 23.8 \ck{03.6--59.8} & 23.0 \ck{03.6--60.6} \\
\textbf{ViT-M/16} & 49.7 \ck{12.5--71.4} & -- & -- \\
\textbf{ViT-M/32} & 40.0 \ck{02.0--64.5} & 25.0 \ck{02.6--61.3} & 23.4 \ck{02.5--63.5} \\
\textbf{ViT-B/14} & 51.1 \ck{11.6--74.3} & -- & -- \\
\textbf{ViT-B/32} & 18.4 \ck{11.7--20.1} & 42.1 \ck{08.2--69.9} & -- \\
\textbf{ViT-L/14} & 78.6 \ck{78.6--78.6} & 60.7 \ck{13.7--76.3} & -- \\
\textbf{ViT-L/16} & 48.8 \ck{08.3--78.1} & -- & -- \\
\textbf{ViT-L/32} & 44.0 \ck{05.3--73.0} & -- & -- \\
\textbf{ViT-H/14} & 78.8 \ck{77.3--80.2} & 48.4 \ck{11.8--75.0} & 11.1 \ck{06.0--66.9} \\
\textbf{ViT-H/16} & 45.3 \ck{12.3--73.5} & -- & -- \\
\textbf{ViT-H/32} & 35.2 \ck{08.7--62.7} & -- & -- \\
\bottomrule
\end{tabular}
}
\end{table}

\section{Forecasting on all corpora}
\label{app:more_experiments}
This section provides additional experiment results across all three pretraining corpora for both settings defined in Sec.~\ref{sec:settings}.
Sec.~\ref{app:setting2_kl_other_datasets} extends Sec.~\ref{sec:kl_divergence} by showing instance-level behavior forecasts for both DFN 2B and Re-LAION 2B EN on Setting 2. 
Sec.~\ref{app:setting2_predictions_with_differences} offers an alternative view across all pretraining corpora, for the type of experiment conducted in Fig.~\ref{fig:setting2_predictions} on DataComp 1B.
Sec.~\ref{app:direct_comparisons} extends the direct metric estimation comparison performed on DataComp 1B (Figs.~\ref{fig:setting1_comparisons} and~\ref{fig:setting2_comparisons}) in Sec.~\ref{sec:aggregate_metrics}, to DFN 2B and Re-LAION 2B EN.

\subsection{Setting 2, forecasting instance-level predictions}
\label{app:setting2_kl_other_datasets}
This section extends the instance-level forecasting analysis performed on DataComp 1B for Setting 2 in Sec.~\ref{sec:kl_divergence}, to the other two pretraining corpora in the model suite we use. 

\begin{figure}[h]
    \centering
    \includegraphics[width=0.8\linewidth]{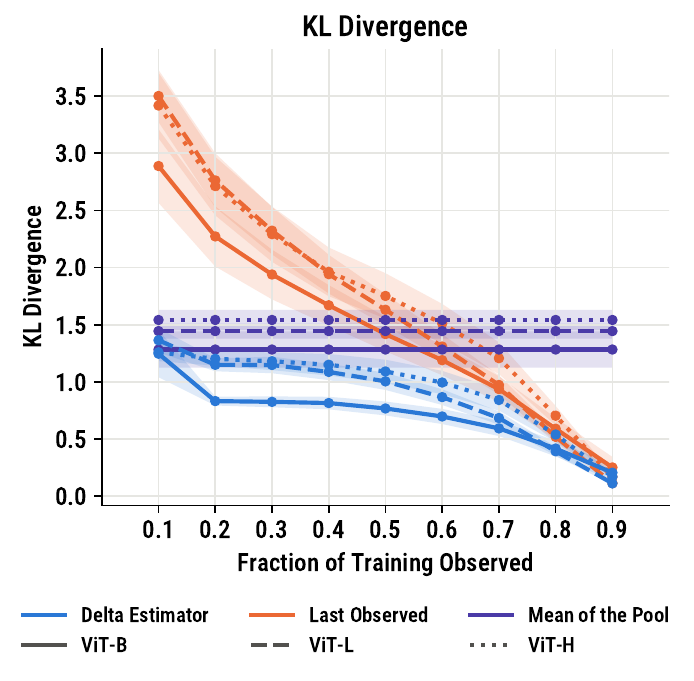}
    \caption{
    \textbf{Instance-level behaviors are estimable in function space with a non-parametric estimator (the Delta estimator) for architectures larger than any in the pool (Setting 2, DFN 2B).
    }
    We show KL divergence from the final checkpoint's distribution to each estimate, averaged over inputs, for held-out ViT-B/L/H runs estimated from a pool of ViT-S/M runs.
    Colors are estimators and line styles are architectures.
    Lines are means over held-out runs with shaded standard errors.
    }
    \label{fig:setting1_kl_dfn2b}
\end{figure}

\noindent\textbf{DFN 2B estimations.}
Fig.~\ref{fig:setting1_kl_dfn2b} illustrates the KL divergences for forecasting performed on the DFN 2B dataset.
As in Fig.~\ref{fig:setting1_kl}, we observe similar forecasting quality on the DFN 2B corpus, throughout training.

\begin{figure}[ht]
    \centering
    \includegraphics[width=0.8\linewidth]{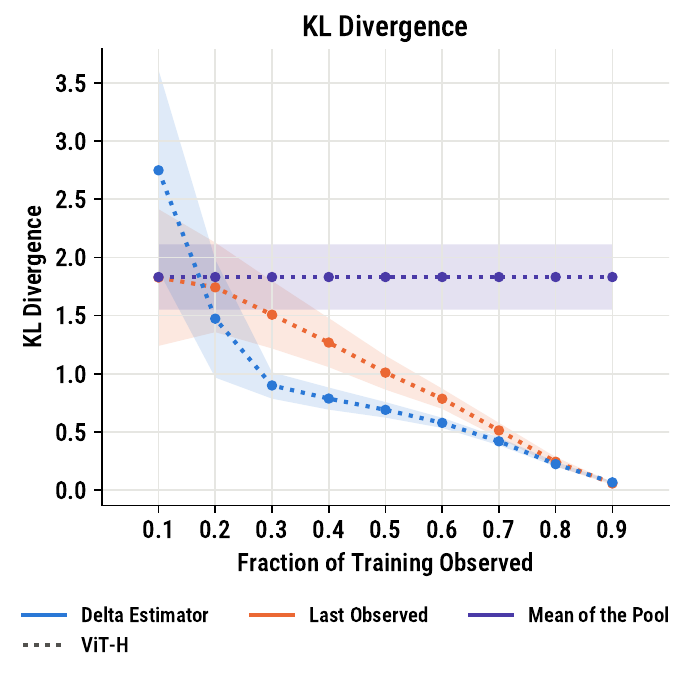}
    \caption{
    \textbf{
    Instance-level behavior forecasting results on Setting 2 over Re-LAION 2B EN.
    }
    Defined identically to Fig.~\ref{fig:setting1_kl_dfn2b}.
    }
    \label{fig:setting1_kl_relaion2b}
\end{figure}

\noindent\textbf{Re-LAION 2B EN difficulty.}
Interestingly, Re-LAION 2B EN forecasting on its five held-out ViT-H runs with the delta estimator, is significantly harder in early training (Fig.~\ref{fig:setting1_kl_relaion2b}): the estimator only starts to improve over the references after 20--30\% of training and converges to the last observed checkpoint forecast at the end of training. 
We hypothesize that early in training, the held-out runs are closest to pool runs whose later trajectory structures differ from their own, making estimates with the delta estimator inherit changes the held-out runs never undergo.
Following the hypothesis, recovery by 30\% of training may occur because the pool runs nearest to a held-out run at that stage follow a trajectory structure similar to its own.
This highlights a core limitation of the delta estimator used in this work: it assumes that the trajectory structure of held-out runs aligns well with that observed in the pool, throughout training.
Nonetheless, the delta estimator outperforms both reference estimators between 30\%--70\% of training, supporting that forecasting is \textit{feasible}.

\subsection{Setting 2, estimating aggregate metrics}
\label{app:setting2_predictions_with_differences}
We report aggregate metrics across all pretraining corpora across the same metrics in Sec.~\ref{sec:aggregate_metrics}, under an \textit{alternative view}, which better showcases the differences between the delta estimator and the reference estimators throughout training.

\noindent\textbf{Alternative view figure structure.}
In contrast to Fig.~\ref{fig:setting2_predictions}, the alternative view shows results in two rows. 
The first row shows the estimation errors from deriving each metric (one-plot-per-column) using the delta estimator on our function coordinates.
The second row shows the \textit{difference between the error obtained by the delta estimator, minus the error achieved with a given reference estimator, through all training fractions}, for each metric (one-plot-per-column).
Negative values indicate that the error achieved by the delta estimator is \textit{lower} than that obtained by a reference, zero indicates the two errors are equal and positive values mean the reference estimator outperforms the delta. 
Lines are the mean of the error difference, with shaded standard error bars.
The error difference between the delta estimator and the last observed checkpoint estimator are colored in \textcolor[HTML]{eb6834}{red}, while the difference between the delta estimator and the mean of the pool estimator are shown in \textcolor[HTML]{4a3aa7}{purple}.

\begin{figure*}[h]
    \centering
    \includegraphics[width=\textwidth]{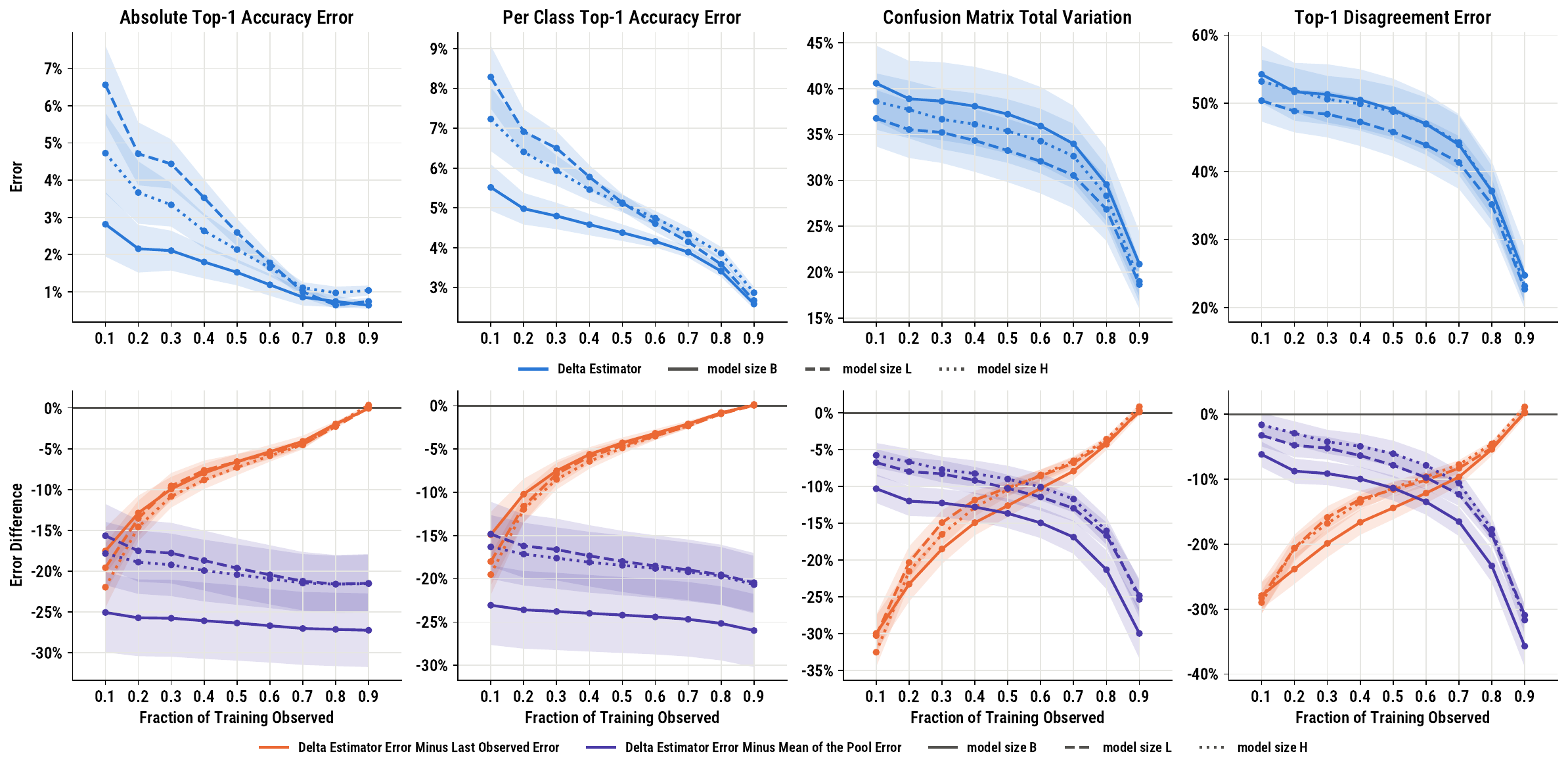}
    \caption{
    \textbf{A different view of Fig.~\ref{fig:setting2_predictions} on differences between the Delta estimator and references when estimating a final checkpoint's performance on four metrics (Setting 2, DataComp 1B).}
    Columns display the error between the final checkpoint's result on a metric and the derived value from the predicted coordinate for the same metric.
    Metrics are equivalent to those used in Sec.~\ref{sec:aggregate_metrics}.
    Left: ``Absolute Top-1 Accuracy Error'', second-left: ``Per-Class Top-1 Accuracy Error'', second-right: the ``Confusion Matrix Total Variation'', and right: ``Top-1 Disagreement Error''.
    Top-row: errors across every metric with the Delta estimator.
    Bottom-row: The Delta estimator error minus errors obtained with each of our reference estimators respectively (\textit{lower values mean the delta estimator is better}).
    Colors denote error difference types, while line-styles are model architectures.
    A non-parametric estimator (the delta) over function space is sufficient to improve estimation quality throughout training compared to the references (meeting them at the end), \textit{for every metric.}
    }
    \label{fig:setting2_predictions_with_differences_dc1b}
\end{figure*}

\begin{figure*}[h]
    \centering
    \includegraphics[width=\textwidth]{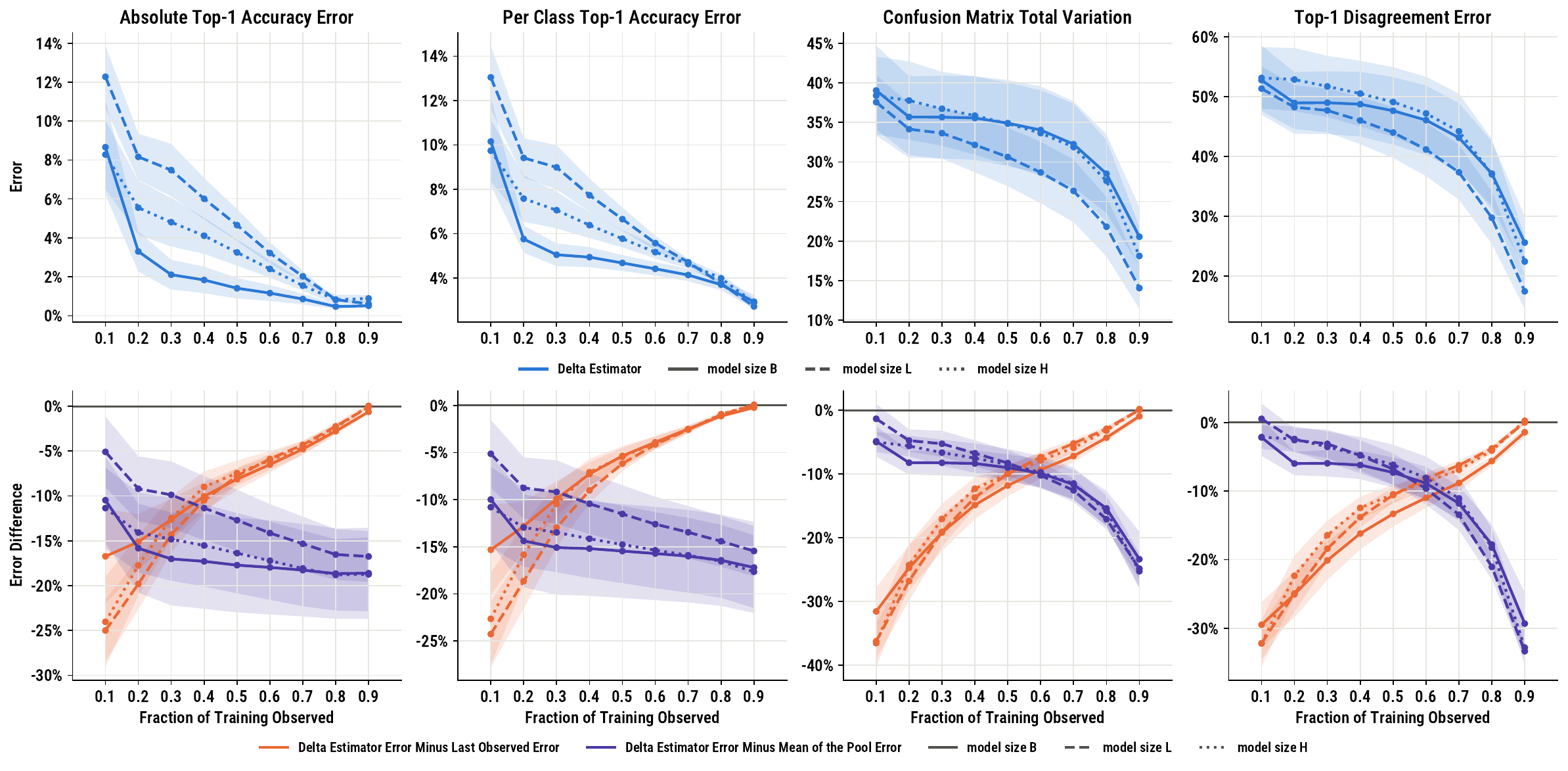}
    \caption{
    \textbf{Four metrics of a final checkpoint are derived from coordinate estimates with a non-parametric estimator better than reference estimators (Setting 2, DFN 2B).
    }
    Layout is identical to Fig.~\ref{fig:setting2_predictions_with_differences_dc1b}, but measured on the DFN 2B pretraining corpora. 
    }
    \label{fig:setting2_predictions_with_differences_dfn2b}
\end{figure*}

\begin{figure*}[h]
    \centering
    \includegraphics[width=\textwidth]{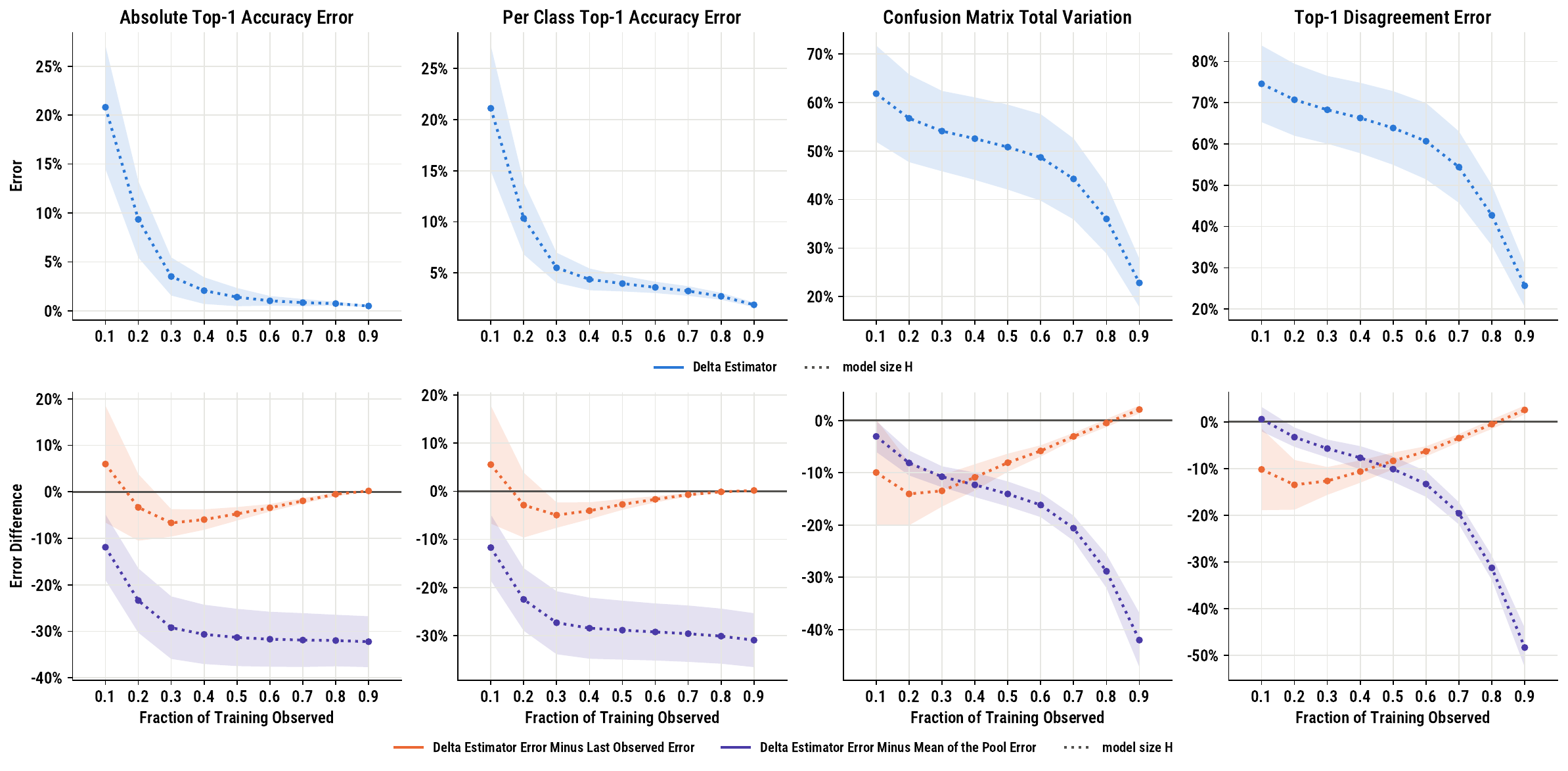}
    \caption{
    \textbf{Overall, four metrics of a final checkpoint are derived from coordinate estimates with a non-parametric estimator better than reference estimators (Setting 2, Re-LAION 2B EN).
    }
    Layout is identical to Fig.~\ref{fig:setting2_predictions_with_differences_dc1b}, but measured on Re-LAION 2B EN. 
    }
    \label{fig:setting2_predictions_with_differences_relaion2b}
\end{figure*}

\noindent\textbf{The results.}
We report the aggregate metric results with the alternate view across all pretraining corpora in Figs.~\ref{fig:setting2_predictions_with_differences_dc1b}--\ref{fig:setting2_predictions_with_differences_relaion2b}.
Across both DataComp 1B (Fig.~\ref{fig:setting2_predictions_with_differences_dc1b}) and DFN 2B (Fig.~\ref{fig:setting2_predictions_with_differences_dfn2b}), the pool structure can be used (e.g., via the delta estimator) to better estimate each metric, compared to the reference estimators, from 20\% of training until converging near the end (90\%).
Similar results are found in the Re-LAION 2B EN dataset (Fig.~\ref{fig:setting2_predictions_with_differences_relaion2b}), though over a smaller range (30\%--80\%), and we make the same hypothesis for it as in App.~\ref{app:setting2_kl_other_datasets}.
Nonetheless, this improvement coupled with those found across the other two datasets support that endpoint forecasting \textit{is feasible} in function space by our comparison scope.

\subsection{Direct metric comparisons in both settings}
\label{app:direct_comparisons}
\label{app:setting1_comparisons}
In this section, we compare the errors achieved by deriving absolute top-1 accuracy and per-class accuracy using function coordinates, compared to estimating each directly from their learning curve, as performed on DataComp 1B in Sec.~\ref{sec:aggregate_metrics}.

\begin{figure*}[h]
    \centering
    \includegraphics[width=\textwidth]{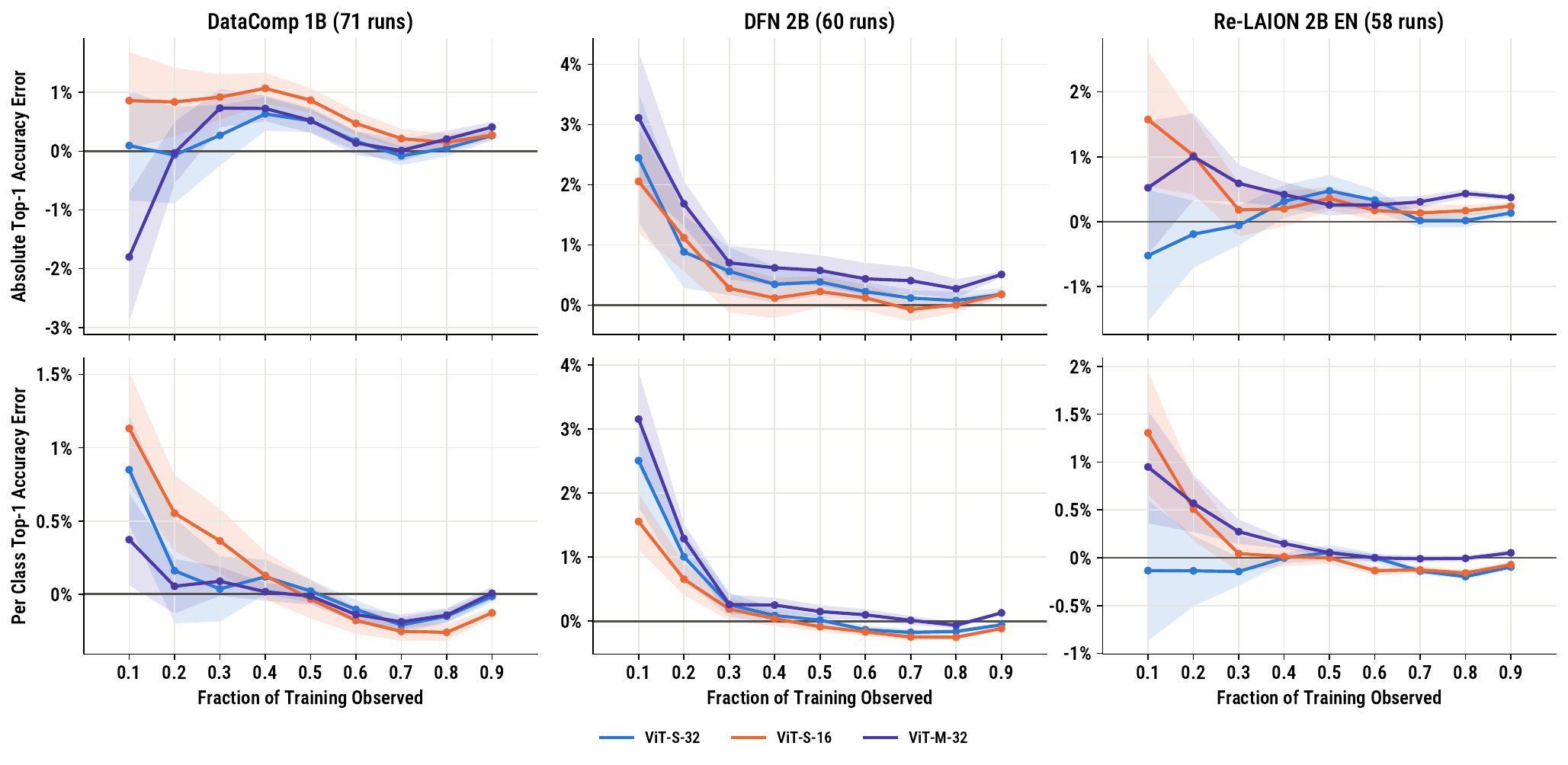}
    \caption{
    \textbf{
    Derived (per-class) accuracy from estimated function coordinates achieve errors near those achieved from estimating each metric directly, after 20\% of training (Setting 1, all pretraining corpora).
    }
    Metrics are rows and are identical to those defined in Fig.~\ref{fig:setting1_comparisons}, while columns are pretraining corpora.
    Each panel plots the error of deriving each metric from the estimated coordinate minus the error of estimating the same metric directly from its own sequence (Sec.~\ref{sec:aggregate_metrics}).
    Colors are architectures, bands are standard errors over held-out runs. 
    Negative values favor the coordinate.
    }
    \label{fig:setting1_all_datasets}
\end{figure*}

\noindent\textbf{Setting 1, all pretraining corpora.}
Fig.~\ref{fig:setting1_all_datasets} shows the direct metric comparisons for all pretraining datasets together. 
From 20\% of training, the error bars for nearly all models and datasets (except for the ViT-M/32 trained on DFN 2B) overlap the 1\% line across both metrics.
Moreover by 30\% of training, in almost all dataset / metric configurations (except for DataComp 1B with absolute top-1 accuracy error), the error difference between deriving each metric from the coordinate and estimating it directly, is barely over 0\% (and at or below it in certain configurations).
Together, these results support that feasibility in well deriving metrics from coordinate estimates is not restricted to runs trained on a particular pretraining dataset (DataComp 1B in Sec.~\ref{sec:aggregate_metrics}).

\begin{figure*}[h]
    \centering
    \includegraphics[width=\textwidth]{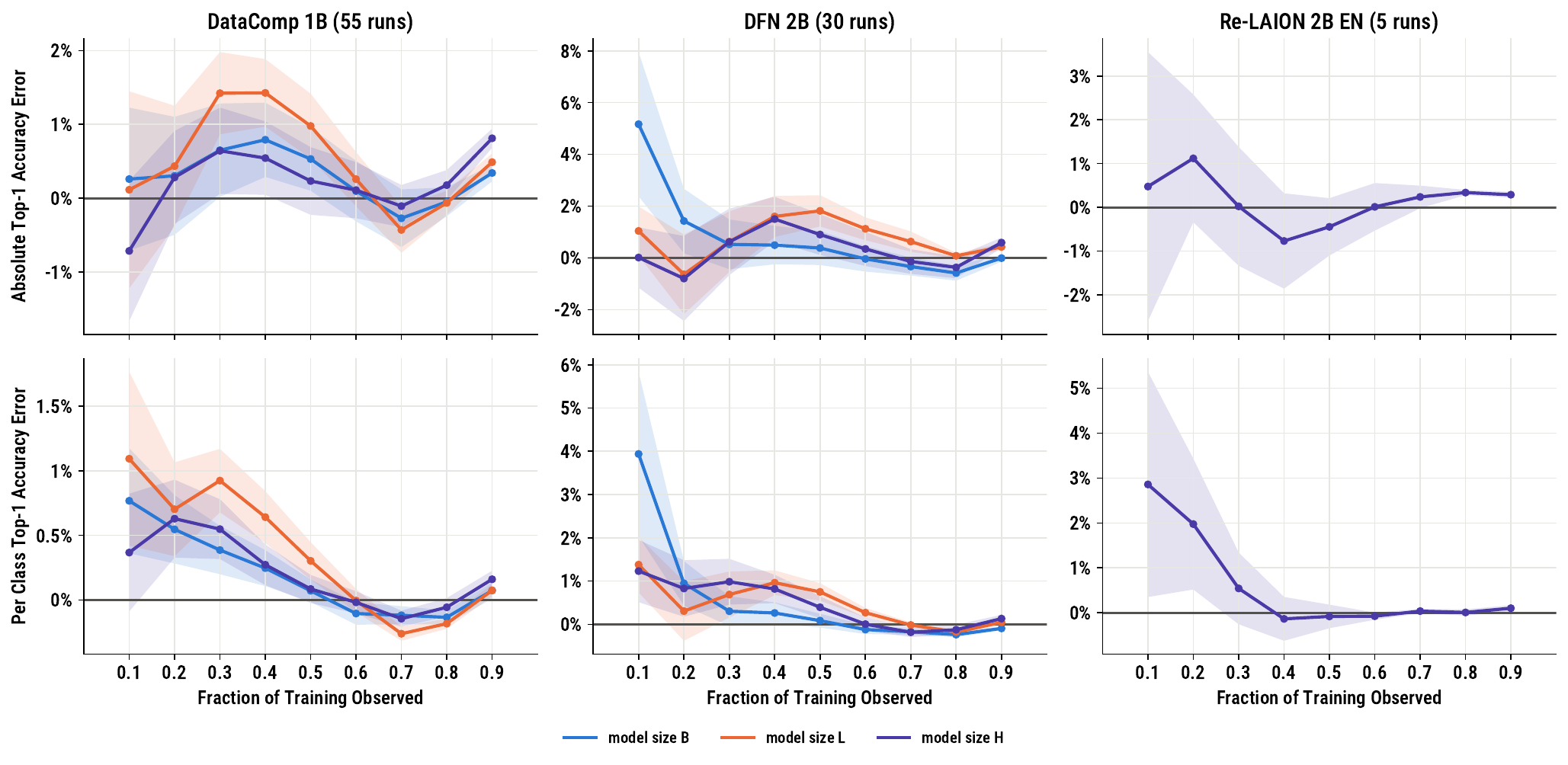}
    \caption{
    \textbf{
    Derived (per-class) accuracy error from estimated function coordinates is close to the error obtained from estimating each metric directly---error bars extend approximately below one point after 20\% of training across nearly all datasets---(Setting 2, all pretraining corpora).
    }
    Metrics are rows and are identical to those defined in Fig.~\ref{fig:setting2_comparisons}, while columns are pretraining corpora.
    The structure of this figure is identical to that of Fig.~\ref{fig:setting1_all_datasets}, but performed across the corpora of Setting 2 (as in Fig.~\ref{fig:setting2_comparisons}).
    }
    \label{fig:setting2_all_datasets}
\end{figure*}

\noindent\textbf{Setting 2, all pretraining corpora.}
Fig.~\ref{fig:setting2_all_datasets} illustrates the same experiment on Setting 2 across all pretraining corpora.
Interestingly, each pretraining dataset yields a different comparison trend throughout training. 
Yet, despite the coordinate forecast tackling a significantly more challenging estimation problem, the comparison error bars across datasets extend below the 1\% line within 20\% of training, and tend to improve as more training is observed.
Overall, these results further support the notion of feasibility for deriving metrics from an estimated coordinate.

\section{Selecting perplexity per metric}
\label{app:p_per_metric}
The main text reports all experiment results using our coordinate system with a delta estimator whose perplexity is chosen according to the best leave-one-out (LOO) KL divergence within the pool (Sec.~\ref{sec:exp_setup}).
Yet, perplexity may also be chosen separately for each metric using the same grid and selection strategy, in each setting experiment configuration.

\begin{table}[h]
\centering
\small
\caption{
\textbf{Setting 1, the best perplexity ($P$) for each metric using the delta estimator in function-space.}
Rows first specify the pretraining dataset, then the metric type used to select perplexity $P$.
For space, we abbreviate the metrics used in our experiments: ``Top-1 Acc'' is ``Absolute Top-1 Accuracy Error'', ``Per-class Acc'' is ``Per-Class Top-1 Accuracy Error'', ``Confusion'' is ``Confusion Matrix Total Variation'', ``Disagreement'' is the ``Top-1 Disagreement Error''.
Columns are architecture sizes, and values are the best perplexity found via the protocol described in Sec.~\ref{sec:exp_setup} for each dataset and architecture size pair.
Note that for all experiment in the main text, we use the best perplexity for the KL divergence.
}
\label{tab:iclr_perplexities_clr}
\resizebox{\linewidth}{!}{
\begin{tabular}{lr|c|c|c}
\toprule
\rowcolor{gray!10} \textbf{Dataset} & \textbf{Metric Type} & \textbf{ViT-S/32} & \textbf{ViT-S/16} & \textbf{ViT-M/32} \\
\midrule
\multirow{5}{*}{\textbf{DataComp 1B}} & Top-1 Acc. & \phantom{0}5 & \phantom{0}5 & \phantom{0}5 \\
 & Per-Class Acc. & \phantom{0}8 & \phantom{0}8 & \phantom{0}8 \\
 & Confusion & 12 & 12 & 12 \\
 & Disagreement & 12 & 12 & 12 \\
 & KL & 12 & 12 & 12 \\
\midrule
\multirow{5}{*}{\textbf{DFN 2B}} & Top-1 Acc. & \phantom{0}5 & \phantom{0}5 & \phantom{0}3 \\
 & Per-Class Acc. & \phantom{0}8 & \phantom{0}8 & \phantom{0}8 \\
 & Confusion & 12 & 12 & 12 \\
 & Disagreement & 12 & 12 & 12 \\
 & KL & 12 & 12 & 12 \\
\midrule
\multirow{5}{*}{\textbf{Re-LAION 2B EN}} & Top-1 Acc. & \phantom{0}5 & \phantom{0}5 & \phantom{0}3 \\
 & Per-Class Acc. & \phantom{0}8 & \phantom{0}8 & \phantom{0}8 \\
 & Confusion & 12 & 12 & 12 \\
 & Disagreement & 12 & 12 & 12 \\
 & KL & 12 & 12 & 12 \\
\bottomrule
\end{tabular}
}
\end{table}
\begin{table}[h]
\centering
\small
\caption{
\textbf{Setting 2, the best perplexity ($P$) for each metric using the delta estimator in function-space.}
Rows are the metric type, defined as in Tab.~\ref{tab:iclr_perplexities_clr}, while columns are datasets. 
Values are the best perplexities found across each dataset and metric type pair.
}
\label{tab:setting1_perplexities_clr}
\resizebox{\linewidth}{!}{
\begin{tabular}{r|c|c|c}
\toprule
\rowcolor{gray!10} \textbf{Metric Type} & \textbf{DataComp 1B} & \textbf{DFN 2B} & \textbf{Re-LAION 2B EN} \\
\midrule
Top-1 Acc. & \phantom{0}5 & \phantom{0}5 & \phantom{0}5 \\
Per-Class Acc. & 12 & 12 & 12 \\
Confusion & 20 & 20 & 20 \\
Disagreement & 20 & 20 & 20 \\
KL & 20 & 20 & 20 \\
\bottomrule
\end{tabular}
}
\end{table}

\noindent\textbf{Best perplexities for function space.}
Tabs.~\ref{tab:iclr_perplexities_clr} and~\ref{tab:setting1_perplexities_clr} show the best perplexities ($P$) for the delta estimator in function space for each metric, using the LOO strategy defined in Sec.~\ref{sec:exp_setup}. 
The $P$ chosen for all experiments in Setting 1 of the main text is given by the values in ``KL'' row, for each dataset and architecture size pair in Tab.~\ref{tab:iclr_perplexities_clr}.
Similarly, the $P$ chosen for all Setting 2 experiments in the main text and App.~\ref{app:setting2_kl_other_datasets}--\ref{app:direct_comparisons} is found by the value at the ``KL'' row in Tab.~\ref{tab:setting1_perplexities_clr}.
The same tables also show the best perplexities for each metric alone, and are those used by the delta estimator when reporting on experiments in this section.

\noindent\textbf{Best perplexities for learning curves.}
Tabs.~\ref{tab:iclr_perplexities_direct} and~\ref{tab:setting1_perplexities_direct} report the best $P$ found when estimating metrics directly via their learning curves (Sec.~\ref{sec:aggregate_metrics}).
Despite our grid-search, we find all datasets use nearly the same $P$ for a given metric-type and setting.

\begin{table}[h]
\centering
\small
\caption{
\textbf{Setting 1, the best perplexity ($P$) for each metric using the delta estimator to directly estimate metrics (top-1 accuracy and per-class accuracy) from their learning curves.}
Rows first specify the pretraining dataset, then the metric whose curve is used to select perplexity for direct estimation.
The structure of this table is identical to that defined in Tab.~\ref{tab:iclr_perplexities_clr}.
}
\label{tab:iclr_perplexities_direct}
\resizebox{\linewidth}{!}{
\begin{tabular}{lr|c|c|c}
\toprule
\rowcolor{gray!10} \textbf{Dataset} & \textbf{Metric Type} & \textbf{ViT-S/32} & \textbf{ViT-S/16} & \textbf{ViT-M/32} \\
\midrule
\multirow{2}{*}{\textbf{DataComp 1B}} & Top-1 Acc. & \phantom{0}8 & \phantom{0}8 & \phantom{0}5 \\
 & Per-Class Acc. & 12 & \phantom{0}8 & 12 \\
\midrule
\multirow{2}{*}{\textbf{DFN 2B}} & Top-1 Acc. & \phantom{0}8 & 12 & \phantom{0}5 \\
 & Per-Class Acc. & 12 & 12 & 12 \\
\midrule
\multirow{2}{*}{\textbf{Re-LAION 2B EN}} & Top-1 Acc. & \phantom{0}8 & \phantom{0}8 &\phantom{0} 5 \\
 & Per-Class Acc. & 12 & 12 & 12 \\
\bottomrule
\end{tabular}
}
\end{table}
\begin{table}[t]
\centering
\small
\caption{
\textbf{Setting 2, the best perplexity ($P$) for each metric using the delta estimator in direct metric estimation.}
Rows are the metric type, defined as in Tab.~\ref{tab:iclr_perplexities_clr}, while columns are datasets. 
Values are the best perplexities found across each dataset and metric type pair.
}
\label{tab:setting1_perplexities_direct}
\resizebox{\linewidth}{!}{
\begin{tabular}{r|c|c|c}
\toprule
\rowcolor{gray!10} \textbf{Metric Type} & \textbf{DataComp 1B} & \textbf{DFN 2B} & \textbf{Re-LAION 2B EN} \\
\midrule
Top-1 Acc. & 20 & 20 & 20 \\
Per-Class Acc. & 20 & 20 & 20 \\
\bottomrule
\end{tabular}
}
\end{table}

\begin{figure*}[t]
    \centering
    \includegraphics[width=\textwidth]{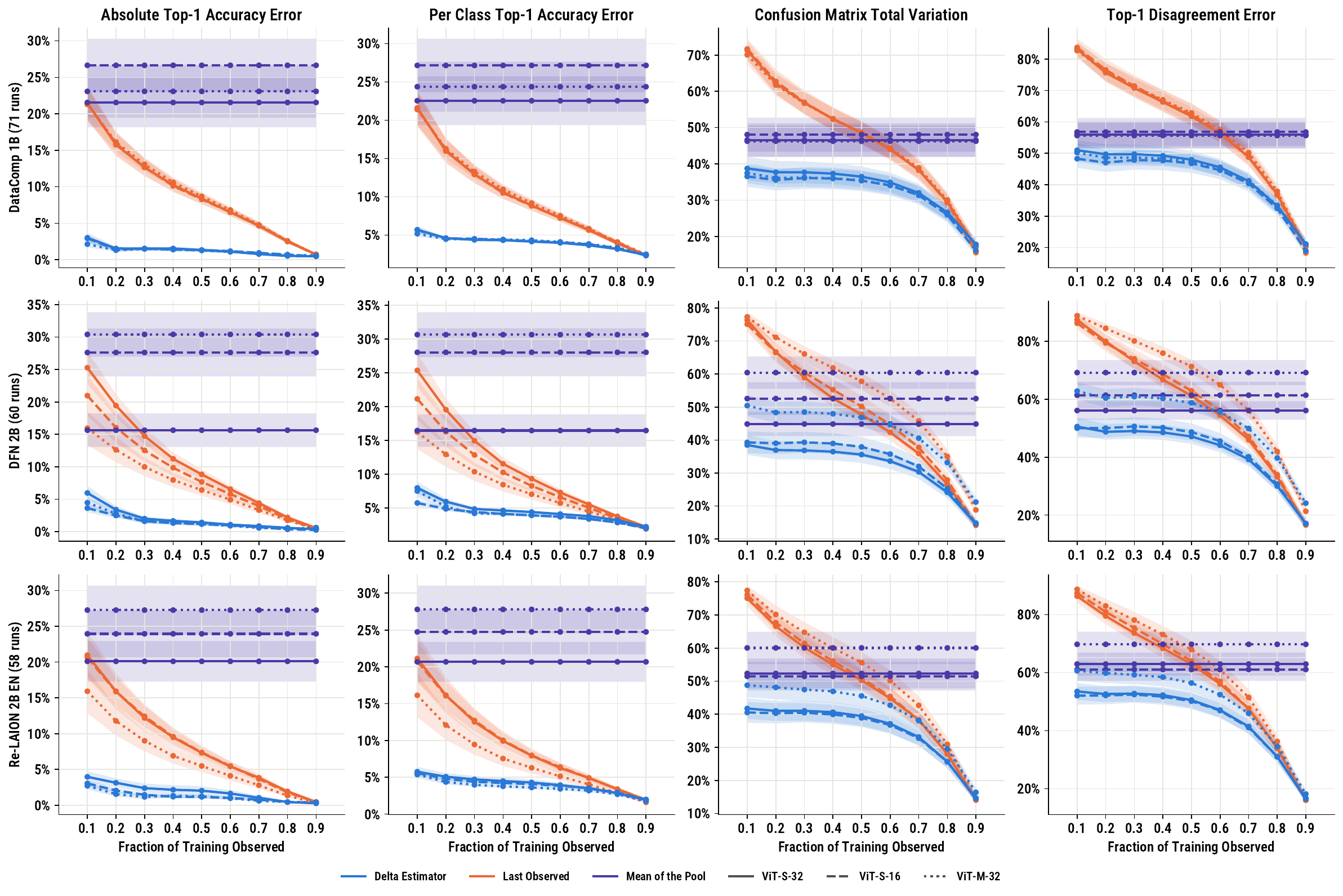}
    \caption{
    \textbf{
    Selecting perplexity per-metric for four metrics, yields similar results to reporting the results on the same four metrics with the perplexity chosen by KL divergence---Fig.~\ref{fig:setting1_predictions}---(Setting 1).
    }
    This figure follows the identical structure to Fig.~\ref{fig:setting1_predictions}, and shows the results with the Delta estimator using the best perplexity (Tab.~\ref{tab:iclr_perplexities_clr}) for each given metric (columns).
    }
    \label{fig:iclr_predictions_pm}
    \vspace{1.0em}
    \includegraphics[width=\textwidth]{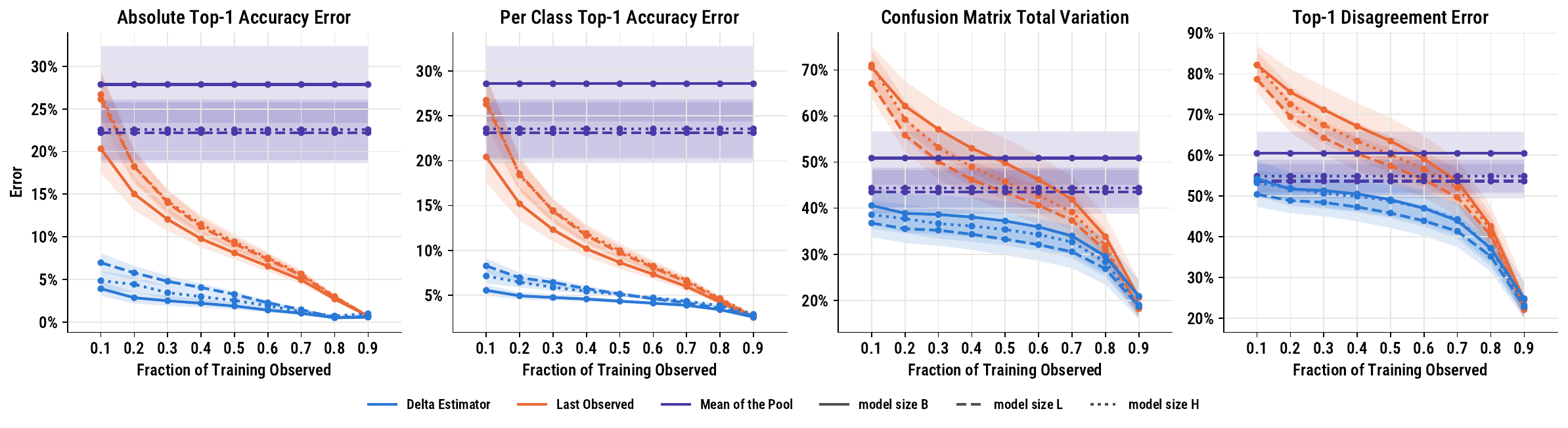}
    \caption{
    \textbf{
    Selecting perplexity per-metric for the same four metrics in the setting of Fig.~\ref{fig:setting2_predictions}, also yields similar results to it (Setting 2, DataComp 1B).
    }
    This figure reports identical experiments to those in Fig.~\ref{fig:setting2_predictions}, though the results on each metric are obtained using the best perplexity for the respective metric (values found in Tab.~\ref{tab:setting1_perplexities_clr}).
    }
    \label{fig:setting1_predictions_pm}
\end{figure*}

\noindent\textbf{Forecasting aggregate metrics using per-metric perplexity.}
Using the perplexities in Tab.~\ref{tab:iclr_perplexities_clr} and~\ref{tab:setting1_perplexities_clr}, we show the results of choosing perplexity according to each metric for the experiments shown in Figs.~\ref{fig:setting1_predictions} and~\ref{fig:setting2_predictions}
with Figs.~\ref{fig:iclr_predictions_pm} and~\ref{fig:setting1_predictions_pm} respectively.
Overall, these figures show similar trends to Figs.~\ref{fig:setting1_predictions} and~\ref{fig:setting2_predictions}, further highlighting the feasibility of deriving arbitrary aggregate metrics from a single coordinate estimate (e.g., from a single perplexity for all metrics).

\begin{figure*}[h]
    \centering
    \includegraphics[width=\textwidth]{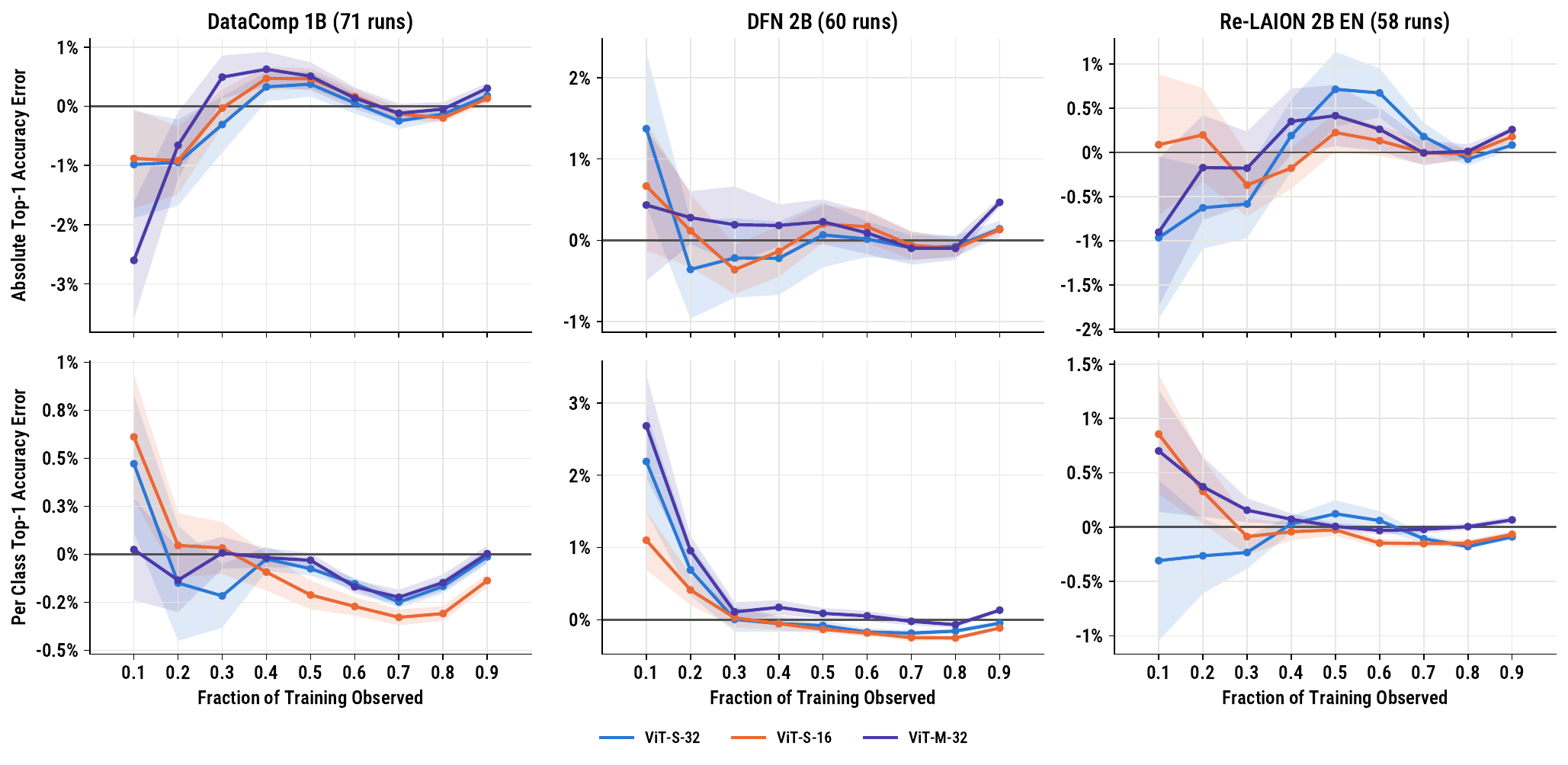}
    \caption{
    \textbf{
    Derived (per-class) accuracy from estimated function coordinates using per-metric perplexity selection achieve errors within a point compared to those achieved from estimating each metric directly, after 20\% of training (Setting 1, all pretraining corpora).
    }
    Metrics are rows and are identical to those defined in Fig.~\ref{fig:setting1_comparisons}, while columns are pretraining corpora.
    Each panel plots the error of deriving each metric from the estimated coordinate minus the error of estimating the same metric directly from its own sequence (Sec.~\ref{sec:aggregate_metrics}).
    Colors are architectures, bands are standard errors over held-out runs. 
    Negative values favor the coordinate.
    }
    \label{fig:setting1_all_datasets_pm}
\end{figure*}

\begin{figure*}[h]
    \centering
    \includegraphics[width=\textwidth]{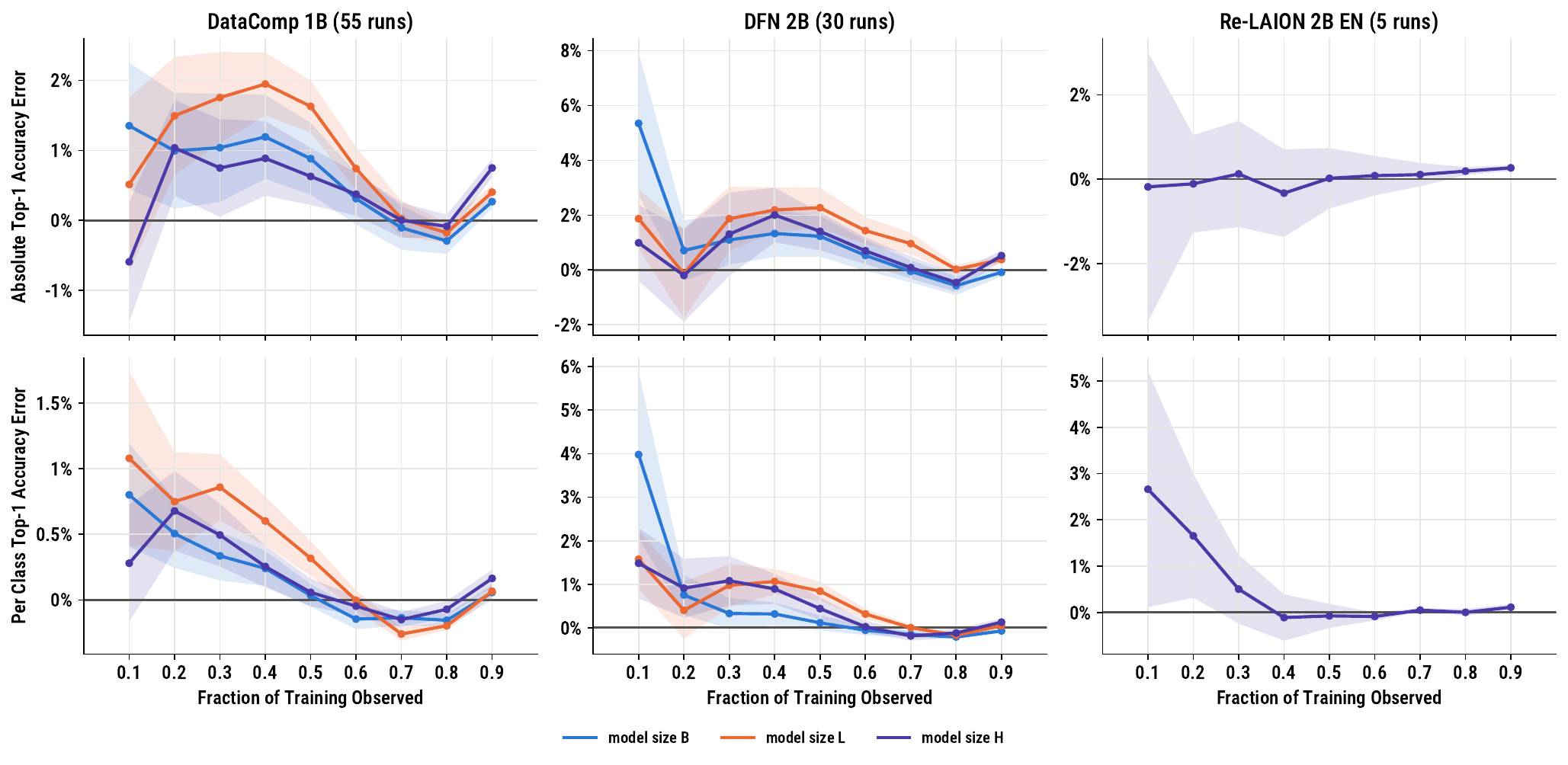}
    \caption{
    \textbf{
    Derived (per-class) accuracy error from estimated function coordinates using perplexities chosen according to each metric, is close to the error obtained from estimating each metric directly (Setting 2, all pretraining corpora).
    }
    Metrics are rows and are identical to those defined in Fig.~\ref{fig:setting2_comparisons}, while columns are pretraining corpora.
    The structure of this figure is identical to that of Fig.~\ref{fig:setting2_all_datasets}.
    }
    \label{fig:setting2_all_datasets_pm}
\end{figure*}

\noindent\textbf{Direct metric comparison using per-metric perplexity.}
We also compare the performance of choosing perplexity for each metric, with that obtained by directly estimating the same metrics (top-1 accuracy and per-class accuracy), as in Sec.~\ref{sec:aggregate_metrics}.
Figs.~\ref{fig:setting1_all_datasets_pm} and~\ref{fig:setting2_all_datasets_pm} illustrate the comparisons across all datasets for settings 1 and 2 respectively.
Overall, the gap between the error observed when deriving the metric from the estimated coordinate and that achieved when estimating the metrics directly, decreases under per-metric selection throughout training in Setting 1 (Fig.~\ref{fig:setting1_all_datasets_pm} vs. Fig.~\ref{fig:setting1_all_datasets}).
Interestingly, selecting $P$ per-metric is slightly worse in Setting 2 in certain dataset / metric configurations. 
We hypothesize this to be due to the misalignment of perplexity selection strategy to evaluation scheme: we select $P$ via LOO on the pool runs---where the architecture size of any ``left out'' run is captured in the remaining pool runs---while we evaluate on unseen larger architecture sizes.
As such, improving the perplexity selection protocol likely improves evaluation results.
Nonetheless, these results further highlight the competitiveness of function-coordinate forecasting compared to direct metric estimation within the scope defined in our work (Sec.~\ref{sec:settings}), and the practicality of deriving all metrics from the estimated function coordinate (e.g., the one obtained by using the KL divergence $P$ as in Sec.~\ref{sec:kl_divergence} and~\ref{sec:aggregate_metrics}).

\section{Selected smoothing}
\label{app:smoothing}
This section specifies the selected smoothing parameter $\lambda$ for all configurations across our two settings. 
Tab.~\ref{tab:iclr_smoothing} reports the $\lambda$ for Setting 1, while Tab.~\ref{tab:setting2_smoothing} shows the $\lambda$ for Setting 2. 
The tables show the smoothing selected for all representations considered in this work: our coordinates (titled ``CLR''), the top-1 accuracy curves (titled ``Top-1 Acc.'') and the per-class accuracy curves (titled ``Per-Class Acc.''). 

\begin{table}[h]
\centering
\small
\caption{
\textbf{Setting 1 smoothing ($\lambda$) selected for each representation system across dataset, architecture pairs.}
Rows first specify the pretraining dataset, then the representation type over which smoothing is computed: the ``CLR''-space denoting our function coordinates (defined in Sec.~\ref{sec:function_space}), the ``Top1-Acc'' sequence for direct metric estimation, and the ``Per-Class-Acc'' sequence for direct metric estimation (described in Sec.~\ref{sec:aggregate_metrics}).
Columns are architecture sizes, and element values correspond to the selected smoothing $\lambda$ for the (dataset, architecture size and representation-system) triple.
Smoothing is selected as discussed in Sec.~\ref{sec:exp_setup}.
}
\label{tab:iclr_smoothing}
\resizebox{0.9\linewidth}{!}{
\begin{tabular}{lr|c|c|c}
\toprule
\rowcolor{gray!10} \textbf{Dataset} & \textbf{System} & \textbf{ViT-S/32} & \textbf{ViT-S/16} & \textbf{ViT-M/32} \\
\midrule
\multirow{3}{*}{\textbf{DataComp 1B}}       & CLR           & 0.45  & 0.40  & 0.45 \\
                                            & Top1-Acc      & 0.00  & 0.00  & 0.00 \\
                                            & Per-Class-Acc & 0.10  & 0.05  & 0.10 \\
\midrule
\multirow{3}{*}{\textbf{DFN 2B}}            & CLR           & 0.40 & 0.35   & 0.45  \\
                                            & Top1-Acc      & 0.00 & 0.00   & 0.00 \\
                                            & Per-Class-Acc & 0.10 & 0.05   & 0.10 \\
\midrule
\multirow{3}{*}{\textbf{Re-LAION 2B EN}}    & CLR           & 0.35 & 0.35   & 0.40 \\
                                            & Top1-Acc      & 0.00 & 0.00   & 0.00 \\
                                            & Per-Class-Acc & 0.10 & 0.10   & 0.15 \\
\bottomrule
\end{tabular}
}
\end{table}
\begin{table}[h]
\centering
\small
\caption{
\textbf{Setting 2, smoothing ($\lambda$) selected for each representation system across dataset.
}
Rows are metric type and defined exactly as in Tab.~\ref{tab:iclr_smoothing}, while columns are datasets.
We select smoothing as described in Sec.~\ref{sec:exp_setup}.
}
\label{tab:setting2_smoothing}
\resizebox{\linewidth}{!}{
\begin{tabular}{r|c|c|c}
\toprule
\rowcolor{gray!10} \textbf{Metric Type} & \textbf{DataComp 1B} & \textbf{DFN 2B} & \textbf{Re-LAION 2B EN} \\
\midrule
CLR & 0.45 & 0.40 & 0.40 \\
Top-1 Acc. & 0.00 & 0.00 & 0.00 \\
Per-Class Acc. & 0.10 & 0.10 & 0.10 \\
\bottomrule
\end{tabular}
}
\end{table}

\end{document}